\documentclass{article}

\usepackage{microtype}
\usepackage{graphicx}
\usepackage{booktabs}
\usepackage{array}
\usepackage{longtable}
\usepackage{needspace}
\newcolumntype{P}[1]{>{\raggedright\arraybackslash}p{#1}}
\usepackage{hyperref}

\usepackage[preprint]{icml2027}
\hypersetup{pdfsubject={}}
\renewcommand{\today}{December 30, 2026}

\usepackage{amsmath}
\usepackage{amssymb}
\usepackage{xcolor}
\usepackage{xspace}
\usepackage{pgfplots}
\pgfplotsset{compat=1.18}
\usepgfplotslibrary{groupplots}
\pgfplotsset{
  ours/.style={very thick, red!80!black},
  refA/.style={thick, blue!75!black},
  refB/.style={thick, green!50!black},
  refC/.style={thick, orange!90!black},
  ipcA/.style={thick, densely dashed, blue!75!black},
  vbest/.style={thick, densely dotted, black!70},
  scatterplot/.style={only marks, mark=*, mark size=0.5pt, fill opacity=0.4, draw opacity=0,
    red!80!black},
}

\usetikzlibrary{arrows.meta,backgrounds,fit,positioning}
\usepackage[capitalize,noabbrev]{cleveref}

\providecommand{\inlinecite}[1]{\citet{#1}}
\providecommand{\egcite}[1]{\citep[e.g.,][]{#1}}

\newcommand{\altair}{Altair\xspace}   %
\newcommand{\hadar}{Hadar\xspace}     %
\newcommand{\orion}{Orion\xspace}     %

\newcommand{\pandadealer}{PandaDealer\xspace}
\newcommand{\linearcomplex}{Linear-Complex\xspace}

\newcommand{\nolan}{NOLAN\xspace}
\newcommand{\lama}{LAMA\xspace}
\newcommand{\scorpion}{Scorpion\xspace}
\newcommand{\symk}{SymK\xspace}
\newcommand{\ragnarok}{Ragnarok\xspace}
\newcommand{\fastdownward}{Fast Downward\xspace}

\icmltitlerunning{Automating Planning Research with AI Agents}

\begin{document}

\twocolumn[
  \icmltitle{Automating Planning Research with AI Agents}

  \begin{icmlauthorlist}
    \icmlauthor{Augusto B.\ Corr\^{e}a}{oxf}
    \icmlauthor{Andr\'{e} G.\ Pereira}{ufrgs}
    \icmlauthor{Jendrik Seipp}{liu}
  \end{icmlauthorlist}

  \icmlaffiliation{oxf}{University of Oxford, United Kingdom}
  \icmlaffiliation{ufrgs}{Federal University of Rio Grande do Sul, Brazil}
  \icmlaffiliation{liu}{Link\"oping University, Sweden}

  \icmlcorrespondingauthor{Augusto B.\ Corr\^{e}a}{augusto.blaascorrea@chch.ox.ac.uk}

  \icmlkeywords{automated planning, AI agents, algorithm discovery}

  \vskip 0.3in
]

\printAffiliationsAndNotice{}

\begin{abstract}
  Automated planners rely on decades of algorithmic research and engineering. So
  far, large language models (LLMs) have helped planning mostly by generating
  plans directly or writing single components inside existing planners.
  In this paper, we show that off-the-shelf AI agents can automate much of the
  research and engineering cycle, building and verifying complete planners from
  scratch. We present three case studies from our own planning research, each
  testing a distinct human--agent workflow aimed at building a state-of-the-art
  planner for a specific planning setting: \hadar for hierarchical task network
  planning, \orion for cost-optimal classical planning, and \altair for agile
  classical planning.
  The three workflows illustrate distinct ways to use AI agents in research:
  providing domain tips when progress stalls, launching orchestrated swarms of
  agents, and periodically feeding back results from large-scale validation runs
  that the agents cannot execute locally.
  In 76 to 123 active hours of development each, all three projects succeeded,
  and every planner surpasses both the strongest published planners in its area
  and the virtual best of all references across nearly 9000 benchmark tasks.
  A closer inspection of the 177 components of the final planners shows that
  synthesis happens more often than invention: only 6 components introduce new
  ideas. Automated verification caught silent soundness bugs before the final
  evaluation. Overall, our results show that AI agents can improve both planner
  engineering and research in automated planning.
\end{abstract}

\section{Introduction}

Large language models (LLMs) and AI agents, i.e., LLMs that autonomously use
tools to pursue a goal, have recently made a significant impact on scientific
discovery \citep{romera-paredes-et-al-nature2024,novikov-et-al-arxiv2025}. In
2026, for example, they have solved several open problems in mathematics,
theoretical computer science and physics
\citep{tsoukalas-et-al-arxiv2026,openai-tenadvances2026,guevara-et-al-arxiv2026}. OpenAI
reported that a swarm of about 10\,000 AI agents proved that solutions of the
Navier--Stokes equations with smooth external forcing can blow up in finite time
\citep{openai-navierstokes2026}, and a mathematician working with Claude proved
the Riemann hypothesis, with the proof verified in Lean
\citep{alpoege-note2026,leanfro-mathlib2026}. In other areas of science, AI
agents have automated parts of the research process, from designing nanobodies
\citep{swanson-et-al-nature2025} to running machine learning experiments and
writing papers about them \citep{lu-et-al-nature2026}.

\begin{figure}[tb]
  \centering
  \begin{tikzpicture}
    \begin{axis}[
        xbar,
        width=0.98\columnwidth,
        height=4.15cm,
        xmin=0, xmax=115,
        xtick={0,25,50,75,100},
        xticklabels={0\%,25\%,50\%,75\%,100\%},
        xlabel={Benchmark tasks solved},
        xlabel style={font=\scriptsize, yshift=1.5pt},
        ytick={0,1,2,3,4},
        yticklabels={
          {Agile\\[-1.5pt]{\fontsize{6}{7}\selectfont\color{black!65}\altair}},
          {Optimal\\[-1.5pt]{\fontsize{6}{7}\selectfont\color{black!65}\orion}},
          {HTN TO opt\\[-1.5pt]{\fontsize{6}{7}\selectfont\color{black!65}\hadar}},
          {HTN PO sat\\[-1.5pt]{\fontsize{6}{7}\selectfont\color{black!65}\hadar}},
          {HTN TO sat\\[-1.5pt]{\fontsize{6}{7}\selectfont\color{black!65}\hadar}}
        },
        yticklabel style={font=\scriptsize, align=right, xshift=1pt},
        xticklabel style={font=\scriptsize},
        ytick style={draw=none},
        axis x line*=bottom,
        axis y line*=left,
        xmajorgrids=true,
        grid style={gray!20},
        ymin=-0.55, ymax=4.55,
        bar width=5.0pt,
        enlarge y limits=false,
        clip=false,
        legend style={
          at={(0.46,1.04)}, anchor=south,
          legend columns=3,
          draw=none, fill=none,
          font=\scriptsize,
          /tikz/every even column/.append style={column sep=5pt},
          /tikz/every odd column/.append style={column sep=2pt},
        },
        legend image code/.code={%
          \draw[#1] (0cm,-0.08cm) rectangle (0.22cm,0.10cm);
        },
      ]
      \addlegendimage{fill=red!80!black!85, draw=red!80!black}
      \addlegendentry{Ours}
      \addlegendimage{fill=blue!75!black!78, draw=blue!75!black}
      \addlegendentry{Best reference}
      \addlegendimage{fill=black!18, draw=black!55}
      \addlegendentry{Virtual best}

      \addplot[
        forget plot,
        fill=red!80!black!85, draw=red!80!black,
        bar shift=2.8pt,
        nodes near coords={\pgfmathprintnumber[fixed,fixed zerofill,precision=1]{\pgfplotspointmeta}\%},
        every node near coord/.append style={
          font=\fontsize{6}{7}\selectfont\bfseries,
          text=red!75!black,
          anchor=west,
          xshift=1.5pt,
        },
      ] coordinates {
        (98.79,0)
        (72.46,1)
        (55.21,2)
        (97.17,3)
        (92.82,4)
      };

      \addplot[
        forget plot,
        fill=black!18, draw=black!55,
        bar shift=-2.8pt,
      ] coordinates {
        (85.14,0)
        (70.85,1)
        (37.46,2)
        (95.41,3)
        (83.10,4)
      };

      \addplot[
        forget plot,
        fill=blue!75!black!78, draw=blue!75!black,
        bar shift=-2.8pt,
      ] coordinates {
        (84.70,0)
        (69.21,1)
        (34.23,2)
        (84.45,3)
        (74.79,4)
      };
    \end{axis}
  \end{tikzpicture}
  \vspace{-1.5ex}
  \caption{Share of benchmark tasks solved by our planners versus the strongest reference and
    the virtual best of all references across all five planning tracks.}
  \label{fig-summary}
\end{figure}
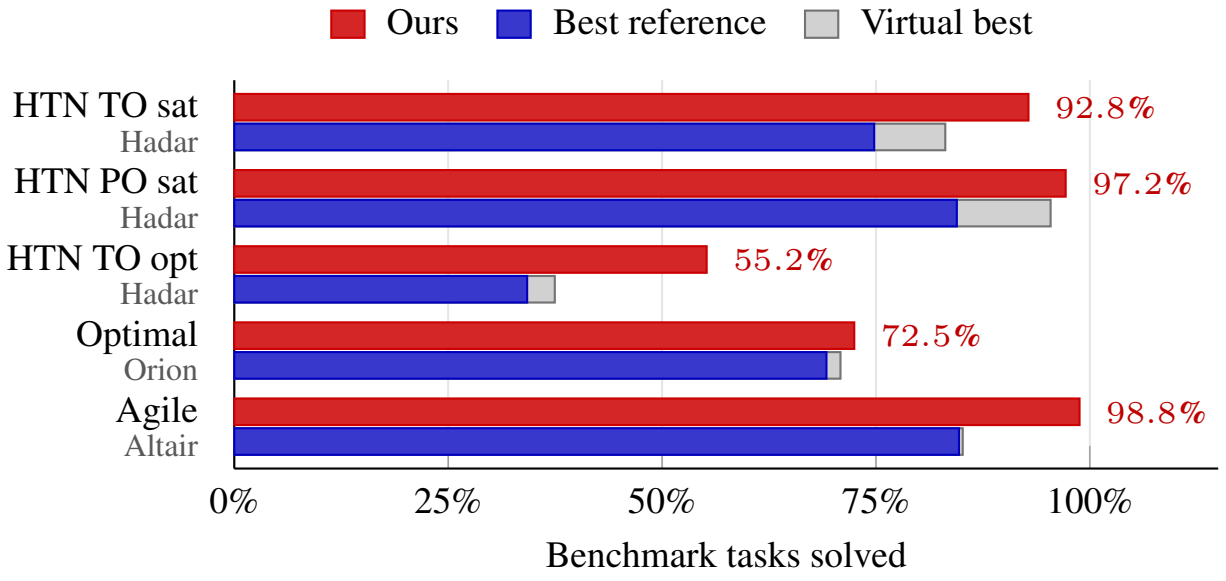

In this work, we show our progress automating research in \emph{automated
planning}. In automated planning, a \emph{planner} must synthesize a
\emph{strategy} --- e.g., a sequence of actions, a policy, or a program --- to
solve a given task. Automated planners are \emph{domain-independent}: they do
not depend on the nature or origin of the problem they solve.

Recent work combining LLMs and automated planning has focused mostly on
synthesizing domain-specific programs or single components integrated into
existing planners
\egcite{silver-et-al-aaai2024,katz-et-al-neurips2024,correa-et-al-neurips2025,tuisov-et-al-icaps2026,pereira-et-al-neurips2026}.
More recently, similar work has used agentic loops to synthesize heuristics
with formal guarantees \citep{pereira-et-al-arxiv2026b}. However, none of these
works aims at automating an entire research pipeline.

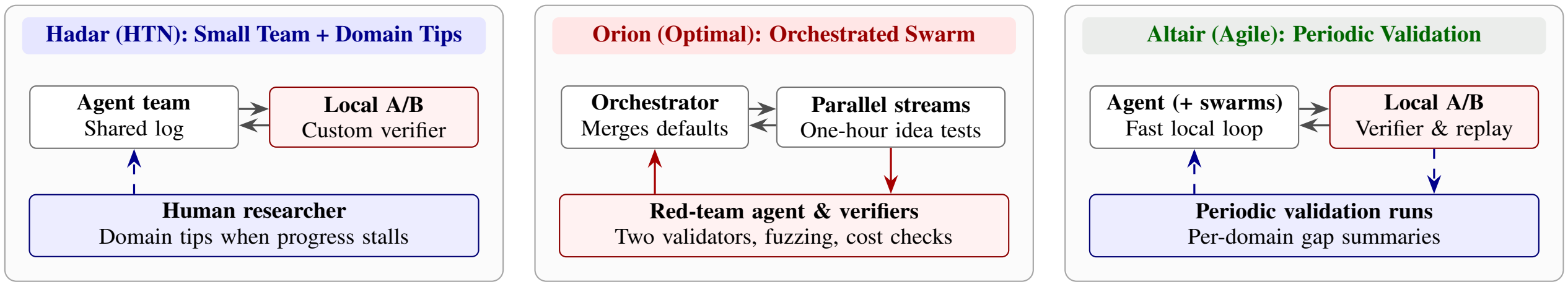
\begin{figure*}[t]
  \centering
  \begin{tikzpicture}[
      >=Stealth,
      font=\scriptsize,
      panel/.style={
        draw=black!35, rounded corners=3.5pt, fill=gray!3,
        inner sep=0pt, minimum width=5.32cm, minimum height=2.95cm
      },
      hdr/.style={
        font=\scriptsize\bfseries, align=center, inner sep=2.5pt,
        rounded corners=2pt, minimum width=4.95cm
      },
      nodebox/.style={
        draw=black!55, rounded corners=2pt, align=center, fill=white,
        inner sep=2.5pt, minimum height=0.64cm, font=\fontsize{6.8}{7.8}\selectfont
      },
      humanbox/.style={nodebox, fill=blue!7, draw=blue!45!black},
      verbox/.style={nodebox, fill=red!5, draw=red!55!black},
      arr/.style={->, semithick, black!70},
      darr/.style={->, semithick, dashed, blue!55!black},
      rarr/.style={->, semithick, red!65!black},
    ]

    \node[panel] (p1) at (0,0) {};
    \node[hdr, fill=blue!10, text=blue!55!black] at (0, 1.15)
      {\hadar (HTN): Small Team + Domain Tips};
    \node[nodebox, text width=2.05cm] (h-ag) at (-1.28, 0.28)
      {\textbf{Agent team}\\Shared log};
    \node[verbox, text width=2.05cm] (h-ev) at (1.28, 0.28)
      {\textbf{Local A/B}\\Custom verifier};
    \node[humanbox, text width=4.62cm, minimum height=0.52cm] (h-hu) at (0, -0.88)
      {\textbf{Human researcher}\\Domain tips when progress stalls};
    \draw[arr] ([yshift=2.5pt]h-ag.east) -- ([yshift=2.5pt]h-ev.west);
    \draw[arr] ([yshift=-2.5pt]h-ev.west) -- ([yshift=-2.5pt]h-ag.east);
    \draw[darr] (h-hu.north -| h-ag.south) -- (h-ag.south);

    \node[panel] (p2) at (5.66,0) {};
    \node[hdr, fill=red!10, text=red!60!black] at (5.66, 1.15)
      {\orion (Optimal): Orchestrated Swarm};
    \node[nodebox, text width=1.82cm] (o-or) at (4.28, 0.28)
      {\textbf{Orchestrator}\\Merges defaults};
    \node[nodebox, text width=2.26cm] (o-st) at (6.80, 0.28)
      {\textbf{Parallel streams}\\One-hour idea tests};
    \node[verbox, text width=4.62cm, minimum height=0.52cm] (o-qa) at (5.66, -0.88)
      {\textbf{Red-team agent \& verifiers}\\Two validators, fuzzing, cost checks};
    \draw[arr] ([yshift=2.5pt]o-or.east) -- ([yshift=2.5pt]o-st.west);
    \draw[arr] ([yshift=-2.5pt]o-st.west) -- ([yshift=-2.5pt]o-or.east);
    \draw[rarr] (o-qa.north -| o-or.south) -- (o-or.south);
    \draw[rarr] (o-st.south) -- (o-qa.north -| o-st.south);

    \node[panel] (p3) at (11.32,0) {};
    \node[hdr, fill=green!10!black!8, text=green!40!black] at (11.32, 1.15)
      {\altair (Agile): Periodic Validation};
    \node[nodebox, text width=2.05cm] (a-ag) at (10.04, 0.28)
      {\textbf{Agent (+ swarms)}\\Fast local loop};
    \node[verbox, text width=2.05cm] (a-ev) at (12.60, 0.28)
      {\textbf{Local A/B}\\Verifier \& replay};
    \node[humanbox, text width=4.62cm, minimum height=0.52cm] (a-cl) at (11.32, -0.88)
      {\textbf{Periodic validation runs}\\Per-domain gap summaries};
    \draw[arr] ([yshift=2.5pt]a-ag.east) -- ([yshift=2.5pt]a-ev.west);
    \draw[arr] ([yshift=-2.5pt]a-ev.west) -- ([yshift=-2.5pt]a-ag.east);
    \draw[darr] (a-ev.south) -- (a-cl.north -| a-ev.south);
    \draw[darr] (a-cl.north -| a-ag.south) -- (a-ag.south);
  \end{tikzpicture}
  \caption{Coordination and feedback in our three case studies: a small team
    given occasional domain tips (\hadar), a parallel swarm with one-hour tests for each idea
    and a red team (\orion), and an agent (later spawning targeted swarms) alternating
    local iteration with periodic large-scale validation summaries (\altair).}
  \label{fig-workflows}
\end{figure*}

We show that off-the-shelf AI agents can automate the end-to-end engineering of
state-of-the-art planners. Specifically, we analyze \emph{how AI agents can
automate the design and implementation of stronger planners}. We focus on tasks
that combine algorithmic research and software engineering, aiming to maximize
planner performance across distinct problem classes. To this end, we study
three projects from our own planning research, each starting from an empty
repository and a short prompt, exploring three different human--agent workflows
for three fragments of planning.

\Cref{fig-workflows} shows the three workflows: a small multi-agent team given
occasional domain tips when progress stalls (\hadar, HTN planning), an
orchestrated swarm that tests each idea in a one-hour experiment and includes a
red-team agent (\orion, cost-optimal classical planning), and agents receiving periodic feedback from large-scale
validation runs that could not be executed locally, akin to nightly
experimental runs (\altair, agile classical planning).

In 76--123 active hours each, all three planners beat both the strongest
published planners and the virtual best of all references across five
competition tracks. \Cref{fig-summary} summarizes the results. In three HTN tracks,
\hadar solves more tasks than the winners of the 2023 International Planning
Competition (IPC 2023) and the union of all IPC 2023 entries. \orion outperforms the IPC
2023 winner \ragnarok and the virtual best of three optimal baselines. Finally,
\altair solves 98.8\% of agile tasks, beating the four-reference virtual best
by nearly 700 tasks.

Our work makes three contributions. First, it presents three case studies
showing how different human--agent workflows can build domain-independent
planners from scratch. Second, it tracks progress over development time:
all three projects pass state-of-the-art baselines within the first 15 active
hours, and later gains are mostly slower. Finally, we assess the originality and soundness of the
implemented components, showing that the agents win primarily through
engineering and synthesis of published techniques rather than the invention of
new ideas, and that automated verification is needed to catch silent soundness
bugs. Overall, our results indicate that a substantial part of planner
engineering and empirical iteration can already be automated, while genuine
algorithmic invention remains limited.

These workflows also raise safety questions. The agents wrote not only the
planners but also many of the checks that their work had to pass, and soundness
bugs appeared in all three projects. We discuss the implications in
\cref{sec-conclusion}.

\section{Background and Setup}\label{sec-background}

\paragraph{Planning Settings and References.} In \emph{hierarchical task network} (HTN)
planning, methods refine compound tasks until only primitive actions remain
\citep{bercher-et-al-ijcai2019}. Tasks specify totally ordered (TO) or partially ordered (PO)
networks under an 1800\,s and 8\,GiB limit; we compare against \pandadealer and
\linearcomplex, the top IPC 2023 entries in the TO and PO tracks
\citep{taitler-et-al-aimag2024}. In \emph{classical planning}, states consist of facts and
actions specify preconditions, effects and costs. \emph{Cost-optimal} planners must return a
cheapest plan within 1800\,s and 8\,GiB; our references are \scorpion \citep{seipp-ecai2024},
\symk \citep{speck-et-al-jair2025} and the IPC 2023 portfolio winner \ragnarok
\citep{drexler-et-al-ipc2023a}. \emph{Agile} planners seek any plan as fast as possible under
a 300\,s and 8\,GiB limit; we compare against \nolan \citep{correa-seipp-icaps2025} and \lama
\citep{richter-westphal-jair2010}, each with two translators: the Python translator of
\fastdownward \citep{helmert-aij2009} and its C++ port from \scorpion
\citep{seipp-et-al-jair2020}. We report results for the C++ port, which solves more
tasks with both planners.

\paragraph{Shared Starting Point.} All three projects ran off-the-shelf AI agents in cloud
containers starting from an empty repository and a short prompt (\cref{app-goals}) specifying
competition rules, no code reuse from existing planners, fast iteration
on small subsets before scaling up, and an 8-hour target to pass a strong baseline. In each
project, the agents first built a minimal planner, benchmark harness and plan checks, then
iterated diagnosis-driven changes behind command-line switches, adopting only verified gains.

\section{Case Studies: Workflows and Planners}\label{sec-cases}

Existing planning frameworks typically separate preprocessing from search and rarely combine
lifted, grounded, symbolic and SAT-based search in one process. Starting from empty repositories,
all three workflows instead built self-contained C++ binaries that integrate multiple search
paradigms under shared time and memory limits, and every planner checks its own plans before
returning them. \Cref{tab-projects} contrasts the three setups; \cref{app-novelty} catalogs
all 177 components of the final planners.

\begin{table}[t]
  \caption{Workflow, development time and code size of the three case studies. Active hours sum
    gaps between consecutive commits shorter than two hours.}
  \label{tab-projects}
  \centering
  \scriptsize
  \setlength{\tabcolsep}{3pt}
  \begin{tabular}{@{}llll@{}}
    \toprule
    & \hadar & \orion & \altair \\
    Setting & HTN & optimal & agile \\
    \midrule
    Model(s) & Opus 5.5, Codex & Opus 5.5 & Fable 5.2 \\
    Agent setup & Team ($\le 3$) & Swarm ($\le 19$) & Solo, then swarms \\
    Human role & Plateau tips & Operational input & Validation summaries \\
    Verification & Custom verifier & Two validators, red team & Verifier, replay \\
    Active hours & 101 & 76 & 123 \\
    Lines of C++ & 16\,279 & 58\,266 & 22\,627 \\
    \bottomrule
  \end{tabular}
\end{table}

\subsection{\hadar (HTN): Small Team with Domain Tips}

Up to three agents worked in parallel, each claiming its tasks in a shared repository log,
until a single agent continued alone on the last day. When the official competition verifier
proved too slow for rapid iteration, the agents wrote a fast custom verifier and checked every
run with it.
Whenever progress plateaued, we supplied domain tips (six ideas in total); the agents tested
every tip in A/B runs like their own hypotheses, adopting four ($h^2$ pruning, incremental
relaxed heuristics, guided lifted search and replanning in a safe mode after a failed plan
check;
\citealp{alcazar-torralba-icaps2015,hoeller-et-al-icaps2018}) while rejecting memoization and
landmark queues \citep{richter-westphal-jair2010}. The agents also diagnosed coverage gaps on
their own, which led to major additions: after reading IPC 2023 tables showing that a SAT-based
planner solved the hardest Woodworking tasks in under 6\,s, the agents built a SAT-based search with its own CDCL solver in four hours. About 25 proposals
became defaults while roughly 50 failed testing or remained optional.

In contrast to external-grounder HTN systems such as \pandadealer and \linearcomplex, \hadar
packs parsing, multi-mode grounding \citep{behnke-et-al-aaai2020} and a time-sliced search
portfolio into one binary. For satisficing tasks, it runs lifted search while grounding
progresses, then shares time across heuristic progression search
\citep{bercher-et-al-ijcai2017,hoeller-et-al-jair2020} with look-ahead
\citep{olz-bercher-socs2023} and stall restarts, width-based exploration and SAT-based
search \citep{schreiber-et-al-icaps2019}, attempting linearization first on partially ordered
tasks \citep{wu-et-al-ipc2023}. For optimal tasks, it combines task-decomposition and LM-cut
bounds with a single-LP potential heuristic repaired for exact admissibility, falling back to
a safe mode whenever internal verification rejects a plan.

\subsection{\orion (Optimal): Orchestrated Swarm}

A swarm of up to 19 agents built \orion: an orchestrator, parallel research streams, dedicated
benchmark runners and a red-team agent that searched for unsound behavior. The orchestrator
coordinated the work and merged successful branches into the default configuration. We made
seven operational adjustments, such as asking for more agents and for a separate session for
each of them, but gave no specific algorithmic tips. Each research stream tested its hypothesis in an
experiment of at most about one hour, with a criterion for rejecting the idea fixed in advance.
Of the 115 proposals, 31 became defaults, 40 became
optional features and 44 were rejected. Both this parallel exploration (which left some algorithms out of the final portfolio) and building
LP, BDD and graph-automorphism solvers from scratch produced a much larger codebase than the
other two projects.

Rather than choosing between explicit abstraction search (\scorpion) and symbolic search
(\symk), \orion integrates both paradigms with specialized algorithms in a single sequential
portfolio whose members share their lower and upper bounds. After a single grounding pass with
native support for conditional effects and axioms, a brief satisficing pass seeds an upper
bound so any algorithm can prove optimality once its lower bound meets it. Five algorithms then run
under individual memory caps with time rollover: automatic permutation-task search with
pattern databases \citep{korf-aaai1997,zahavi-et-al-aij2008}, operator-sequencing Benders
decomposition \citep{davies-et-al-icaps2015}, symmetry-reduced orbit search with stubborn
sets, dominance pruning, forced zero-cost chains and saturated cost partitioning
\citep{domshlak-et-al-icaps2012,wehrle-helmert-icaps2014,torralba-ijcai2017,seipp-et-al-jair2020,speck-seipp-icaps2022},
symbolic bidirectional search \citep{speck-et-al-jair2025}, and LP-guided A*.

\subsection{\altair (Agile): Periodic Validation Feedback}

\altair was built in 123 active hours (22\,627 lines of C++) with zero algorithmic tips. For
most of the project, a single agent iterated rapidly on local subsets while we periodically
paused to run large-scale validation evaluations that the agent could not execute locally and
committed summarized per-domain failure tables. These periodic summaries exposed gaps such as
dead ends invisible to delete relaxation, axiom-heavy overhead and slow heuristic evaluation
on large schemas. In the final two days, the agent also spawned ten targeted swarms (31
branches in total) to address the remaining bottlenecks in individual domains in parallel before merging
verified improvements back into defaults.

Instead of running a separate translation pass before grounded search like \lama and \nolan,
\altair interleaves resumable threaded grounding with two lifted best-first searches (one
using goal-count, novelty and unary-projection queues, the other a decomposed lifted delete
relaxation; \citealp{correa-et-al-icaps2020,correa-et-al-icaps2021,lauer-et-al-ijcai2021,correa-seipp-icaps2022}),
and on large tasks with early relaxed reachability first tries an incrementally enlarged
object subset. Before and after grounding, it applies structural preprocessing (reversing
split-action encodings, composing locked ground operator chains, $h^2$ pruning, linear
counter invariants and relaxed-operator decomposition) and then time-shares multi-queue
greedy best-first search (combining FF, landmarks, width-2 novelty, single-use-fact
propagation, counter- and resource-based dead-end checks, widened dead-end certificates,
residual object symmetries and self-monitoring look-ahead;
\citealp{hoffmann-nebel-jair2001,richter-westphal-jair2010,lipovetzky-geffner-ecai2012,vidal-icaps2004}),
randomized probes, width search \citep{lipovetzky-geffner-aaai2017} and targeted auxiliary
episodes (plan-space local search, goal perimeter and counter-step search), shortening long
plans and replaying every plan against the raw task before output.

\begin{figure*}[t]
  \centering
  \includegraphics{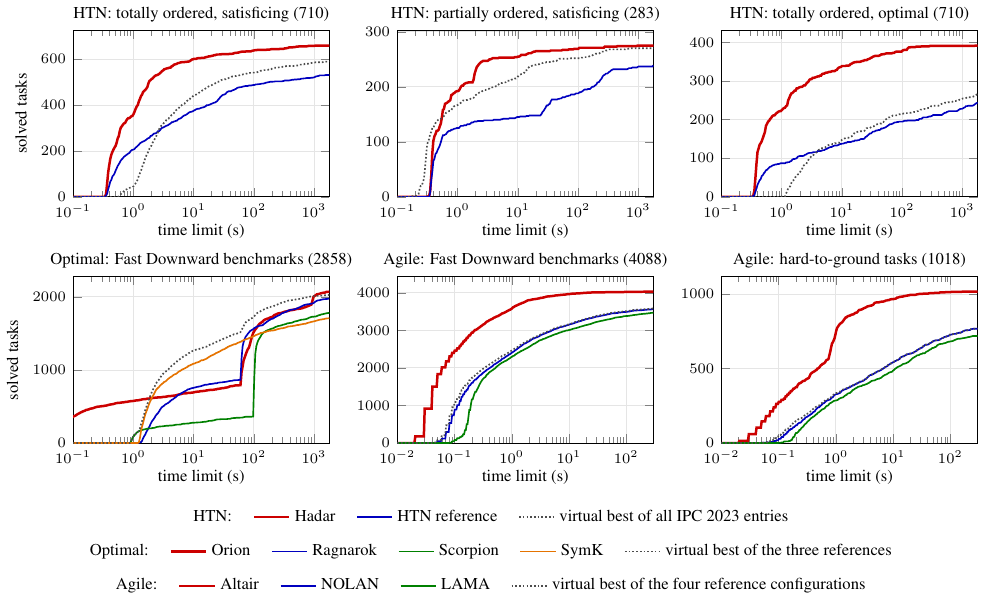}
  \caption{Solved tasks over time (log scale) under the limits of \cref{tab-results} (the
    agile suite splits into standard and hard-to-ground panels). At the full time limit,
    our planners lead in all tracks. \hadar and \altair match the full-limit coverage of the
    strongest references within seconds, whereas \orion trails the best reference from 2 to
    116\,s. Dotted: virtual best of all official IPC 2023 HTN entries, of the three optimal
    references, or of the four agile reference configurations.}
  \label{fig-cactus}
\end{figure*}

\section{Empirical Results}\label{sec-results}

\paragraph{Setup.} We evaluate \hadar on 710 TO and 283 PO tasks from the HTN tracks of
IPC 2023, \orion on all 2858 tasks of the standard \fastdownward optimal collection (1847
STRIPS and 1011 ADL tasks across 90 domains), and \altair on all 4088 standard \fastdownward
satisficing tasks plus 1018 hard-to-ground tasks \citep{lauer-et-al-ijcai2021}. We
consider three of the six HTN tracks of IPC 2023 (TO satisficing, PO satisficing and TO
optimal) and compare all planners by coverage, although the satisficing tracks also score plan
quality. For all classical planners, we count a task as solved only if the
standard competition verifier accepts the plan. Every HTN plan passed the agents' custom verifier,
and every shared optimal plan matched known optimal costs.\footnote{For HTN
runs we report $\max(\text{wall}, \text{CPU})$ time so multi-threaded PO runs gain no
wall-time advantage.} \Cref{tab-results} summarizes coverage, virtual-best baselines and
unique solves; \cref{fig-cactus} shows coverage over time; \cref{app-domains} gives per-task
scatter plots (\cref{fig-scatter}) and per-domain tables.

\begin{table}[t]
  \caption{Solved tasks of our planners, the strongest reference, the virtual best of all
    references (VB) and unique solves ($+$/$-$: ours only vs.\ best reference only). Limits:
    HTN and optimal 1800\,s / 8\,GiB; agile 300\,s / 8\,GiB.}
  \label{tab-results}
  \centering
  \small
  \setlength{\tabcolsep}{1.9pt}
  \begin{tabular}{@{}lrlrrrr@{}}
    \toprule
    Track & Tasks & \multicolumn{2}{c}{Best reference} & VB & Ours & Unique \\
    \midrule
    HTN, TO sat. & 710 & \pandadealer & 531 & 590 & \textbf{659} & 133\,/\,5 \\
    HTN, PO sat. & 283 & \linearcomplex & 239 & 270 & \textbf{275} & 36\,/\,0 \\
    HTN, TO opt. & 710 & \pandadealer & 243 & 266 & \textbf{392} & 149\,/\,0 \\
    Optimal & 2858 & \ragnarok & 1978 & 2025 & \textbf{2071} & 149\,/\,56 \\
    Agile & 5106 & \nolan & 4325 & 4347 & \textbf{5044} & 720\,/\,1 \\
    \bottomrule
  \end{tabular}
\end{table}

\paragraph{HTN Planning (\hadar).} \hadar beats both the IPC 2023 track winners and the union
of all official IPC 2023 entries in all three tracks (\cref{tab-results}). On partially ordered
and optimal tasks, the references solve no task that \hadar misses, and all shared optimal
costs agree; on totally ordered satisficing tasks, \pandadealer solves only 5 tasks that
\hadar misses. \hadar reaches each reference's full 1800\,s coverage within 1.3--2.5\,s
(\cref{fig-cactus}) and beats or ties the reference in 49 of 50 domain groups across all tracks
(\cref{tab-domains-htn-to,tab-domains-htn-po}).

\paragraph{Optimal Planning (\orion).} \orion solves 2071 of the 2858 tasks, more than
\ragnarok (1978), \scorpion (1780), \symk (1710) and the three-reference virtual best (2025;
\cref{tab-results}). Compared to the virtual best, \orion solves 109 additional tasks and
misses 63. \orion beats \ragnarok on both subsets, narrowly on STRIPS (1396 vs.\ 1386) and
clearly on ADL (675 vs.\ 592, with 92 vs.\ 9 unique solves). The virtual best is slightly ahead
of \orion on STRIPS (1404) but far behind on ADL (621). On the 140 tasks of the IPC 2023 optimal
track, \orion solves 87 tasks and \ragnarok 70. Across 64 domain groups
(\cref{tab-domains-optimal}), \orion beats \ragnarok in 28, ties in 23 and trails in 13. All
planners agree on the optimal costs of the tasks they share, \symk proves the same 22 tasks
unsolvable as \orion, and no lower bound computed during evaluation exceeded any known plan
cost. Unlike \hadar and \altair, \orion overtakes its references late in the run
(\cref{fig-cactus}). It leads during the first 2\,s because it skips external translation, but
trails the best reference from 2 to 116\,s while it runs its Benders slice and builds
abstractions. It then stays close to \ragnarok and pulls ahead for good after 930\,s, when its
symbolic search solves most of the additional tasks.

\paragraph{Agile Planning (\altair).} \altair delivers the largest lead of the three projects,
solving 98.8\% of agile tasks (5044 of 5106; agile score 4900.8 vs.\ 3754.6 for \nolan),
beating every reference (\lama 4186, \nolan 4325) and the four-configuration virtual best by
697 tasks (698 unique solves vs.\ 1 missed; \cref{tab-results}). The gain spans both the
standard collection (4028 vs.\ 3558) and hard-to-ground tasks (1016 vs.\ 767). \altair leads
at every time limit (\cref{fig-cactus}), matches \nolan's full 300\,s coverage in 1.00\,s (and
the four-reference virtual best in 1.02\,s), runs roughly five times faster in median runtime
on shared tasks (0.07 vs.\ 0.38\,s), and beats or ties the best reference in all 74 domain
groups (42 wins, 32 ties and 0 losses; \cref{tab-domains-agile}).

\begin{figure}[!tb]
  \centering
  \begin{tikzpicture}
    \begin{axis}[
        width=\columnwidth, height=3.7cm,
        xlabel={active development hours},
        ylabel={coverage / reference},
        xmin=0, xmax=125, ymin=0, ymax=1.95,
        ytick={0,0.5,1,1.5},
        legend pos=south east, legend style={font=\scriptsize, inner sep=2pt, draw=gray!50},
        tick label style={font=\scriptsize}, label style={font=\footnotesize},
        grid=major, grid style={gray!20}]
      \addplot[thick, blue!75!black, mark=*, mark size=1.2pt] coordinates {
        (0,0) (0.8,0.736) (1.6,1.054) (18.1,1.246) (44.1,1.327)
        (68.5,1.324) (88.8,1.356) (95.3,1.371) (98.5,1.409)};
      \addlegendentry{\hadar}
      \addplot[thick, red!80!black, mark=square*, mark size=1.2pt] coordinates {
        (0,0) (1.8,0.909) (4.2,1.455) (11.2,1.394) (12.7,1.515) (17.6,1.576)
        (34.1,1.485) (46.6,1.545) (51.0,1.515) (68.1,1.818)};
      \addlegendentry{\orion}
      \addplot[thick, green!50!black, mark=triangle*, mark size=1.4pt] coordinates {
        (0,0) (14.1,1.460) (18.3,1.470) (21.3,1.535) (28.6,1.609) (37.2,1.637)
        (46.0,1.651) (70.2,1.642) (89.8,1.647) (99.5,1.647) (103.4,1.688)
        (106.0,1.693) (120.5,1.740) (123.0,1.744)};
      \addlegendentry{\altair}
      \addplot[dashed, black!60, domain=0:125] {1};
      \node[font=\fontsize{6}{7}\selectfont, text=black!65, anchor=south east] at (axis cs:90,1.0) {reference};
    \end{axis}
  \end{tikzpicture}
  \vspace{-1ex}
  \caption{Coverage relative to each project's local development reference over active
    development hours (starting from an empty repository at $(0,0)$): \hadar on TO sat at
    30\,s vs.\ \pandadealer, \orion on IPC 2023 optimal at 30\,s vs.\ \scorpion, and \altair
    on IPC 2018+2023 agile at 300\,s vs.\ \nolan.}
  \label{fig-trajectory}
\end{figure}
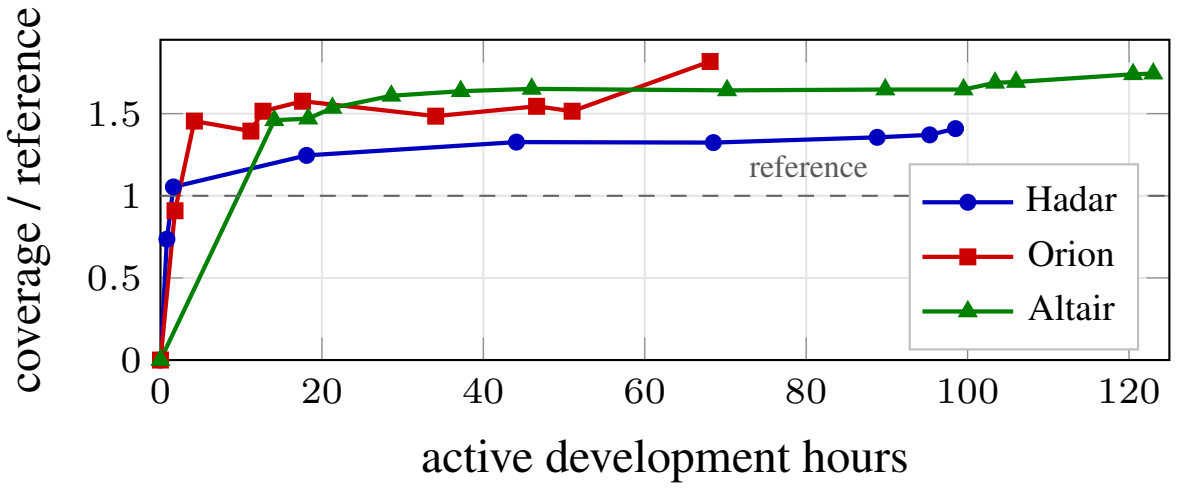

\paragraph{Progress over Development Time.} \Cref{fig-trajectory} plots relative
coverage from an empty repository over active development hours in the agents' local runs.
\hadar and \orion surpass their reference baselines within the first few active hours (under 2\,h and 5\,h, respectively), and \altair
is already well above its reference at its first logged full checkpoint (14.1\,h). Thereafter,
\hadar and \altair improve slowly: \hadar goes from 1.05 to 1.41 times the reference coverage
in 97 further active hours, and \altair from 1.46 to 1.74 in 109 hours, including its late
swarms. \orion fluctuates between 1.39 and 1.58 for almost 50 hours, but rises to 1.82 at its
last checkpoint, so its gains may not have leveled off.

\section{Novelty: Synthesis over Invention}\label{sec-novelty}

To separate rapid engineering from algorithmic invention, we classify every
component of the three final configurations against the planning literature
(\cref{app-novelty}). \Cref{tab-novelty} summarizes the audit: out of 177 components, 128 are
standard re-implementations or engineering support, 43 adapt or combine known techniques, and
only 6 have no counterpart in our literature review. None of \hadar's 4 new components came
from our human tips (all four adopted tips are standard or adapted techniques). Agents also
occasionally presented known techniques \citep{seipp-helmert-jair2018,seipp-helmert-icaps2019}
as new variants.

\begin{table}[tb]
  \caption{Literature audit of all 177 components of the final planners (\cref{app-novelty}).}
  \label{tab-novelty}
  \centering
  \small
  \setlength{\tabcolsep}{3.5pt}
  \begin{tabular}{@{}lrrrrrr@{}}
    \toprule
    & \multicolumn{2}{c}{Standard} & \multicolumn{2}{c}{Synthesis} & & \\
    \cmidrule(lr){2-3} \cmidrule(lr){4-5}
    Planner & Re-impl. & Eng. & Adapt. & Comb. & New & Total \\
    \midrule
    \hadar & 24 & 12 & 7 & 3 & 4 & 50 \\
    \orion & 26 & 10 & 6 & 2 & 1 & 45 \\
    \altair & 29 & 27 & 19 & 6 & 1 & 82 \\
    \midrule
    Total & 79 & 49 & 32 & 11 & 6 & 177 \\
    \bottomrule
  \end{tabular}
\end{table}

\paragraph{Clearest Algorithmic Contributions.} Three of the 6 new components represent the
clearest algorithmic ideas:
\begin{itemize}\setlength{\itemsep}{1pt}\setlength{\parskip}{0pt}
  \item \emph{Single-LP HTN Potential Heuristic with Dual Repair (\hadar):} Solves one
    operator-counting linear program per planning task whose dual yields admissible task and fact
    potentials at every search node, extending classical potentials
    \citep{pommerening-et-al-icaps2014,pommerening-et-al-aaai2015} to HTN planning with an
    exact feasibility repair so numerical tolerances cannot break admissibility. Prior HTN
    heuristics based on linear or integer programming solve a new program for every node
    \citep{hoeller-et-al-ijcai2020,olz-et-al-ecai2024}, and \inlinecite{quenard-et-al-icaps2025}
    use a relaxed MaxSAT encoding.
  \item \emph{Automatic Permutation Detection (\orion):} Identifies bijection operators in
    grounded tasks and automatically re-encodes them as token moves for symmetric pattern
    databases \citep{korf-aaai1997,zahavi-et-al-aij2008}, generalizing hand-crafted encodings
    \citep{buechner-et-al-icaps2022wshsdip}. Across our 90 optimal domains, it triggers only on
    Rubik's Cube.
  \item \emph{Single-Use-Fact Propagation (\altair):} Tracks remaining transition counts on
    variable groups consuming facts no action can restore, pruning dead ends and forbidden
    actions without solving flow LPs
    \citep{vandenbriel-et-al-cp2007,bonet-vandenbriel-icaps2014}. Integer operator-counting
    constraints could express similar conditions, but their usual LP relaxation loses
    integrality and thus the parity of the counts. Separating functions over the field
    $\mathbb{F}_2$ \citep{christen-et-al-icaps2022} detect unsolvability with parity arguments
    alone, whereas \altair combines parity with bounds on the counts.
\end{itemize}
Examples of new combinations (\cref{app-novelty}) are pairing HTN look-ahead with stall restarts in \hadar \citep{olz-bercher-socs2023}, embedding
forced zero-cost action chains inside symmetry-reduced orbit search in \orion
\citep{coles-coles-ecai2010,domshlak-et-al-icaps2012}, and combining online self-monitoring
with relaxed-plan look-ahead \citep{vidal-icaps2004} or projected LM-cut with detected
resource-budget sums \citep{helmert-domshlak-icaps2009} in \altair.

\paragraph{Why Synthesis Dominates.} Across all three workflows, the agents won mainly by
adapting, combining and engineering published techniques rather than inventing new ones.
Building a complete planner requires substantial standard infrastructure, and human
competition winners also rarely introduce more than one or two wholly new algorithms. Two
further aspects of our workflows curbed invention: benchmark-driven iteration rewards
reliable combinations over speculative ideas, and AI agents tend to reuse published methods,
as also observed for LLM-generated research papers \citep{gupta-pruthi-acl2025}. Even though
\orion's prompt explicitly asked for bold new algorithms (\cref{app-goals}), only 1 of its
45 components is new,
reflecting both limited invention and the pressure to show a benefit within one hour.

\section{Soundness and Limitations}\label{sec-limitations}

\paragraph{Verification and Silent Soundness Bugs.} Only \orion's
prompt explicitly demanded correct plans (\cref{app-goals}), but all three workflows built
thorough verification: in-planner plan
checks, independent harnesses, optimal cost and bound cross-checks, testing on small tasks and
red-teaming. In the HTN project, differential testing of the agent-built verifier against the
official competition verifier even exposed soundness bugs in the official verifier itself,
which accepted incomplete decompositions and non-executable plans.

Without line-by-line human code review, the central hazard in high-speed agent development is
\emph{silent soundness bugs} that look like coverage gains while breaking correctness. All
three projects introduced such bugs during development: an inadmissible heuristic variant in
\hadar caught by cost cross-checks, an unsound dead-end check in \altair caught through a
counterexample, and parser or grounder bugs causing spurious ``unsolvable'' claims in \hadar
and \orion. Automated verification caught each of these defects before final evaluation.

\paragraph{Scope and Observational Limitations.} Because our three projects varied in planning
setting, model, agent setup and human involvement, they serve as observational case studies
demonstrating feasibility rather than controlled experiments isolating individual workflow
choices. As in standard planner engineering, the agents diagnosed failures on public
historical IPC suites; genuinely unseen IPC 2027 domains remain the clean test of
generalization. Finally, the reliability of automated iteration depends on verifier strength.
Satisficing plan validity is cheaply machine-checkable, making agile and satisficing loops
highly reliable. By contrast, optimality on newly solved tasks (where no reference planner
solves the task) and unsolvability lack cheap independent certificates, and our reported HTN
plans currently rely on the agent-built verifier rather than the slow official one.

\section{Related Work}\label{sec-related}

\paragraph{Autonomous Coding and Research Agents.} SWE-bench tests whether LLMs can resolve
real GitHub issues \citep{jimenez-et-al-iclr2024}, and AlphaCode performs competitively in
programming contests \citep{li-et-al-science2022}. Evolutionary program search improves code
against a fixed evaluator, from single functions in FunSearch
\citep{romera-paredes-et-al-nature2024} and Evolution of Heuristics \citep{liu-et-al-icml2024}
to entire files in AlphaEvolve \citep{novikov-et-al-arxiv2025}. End-to-end research agents
automate small machine learning experiments and paper drafting \citep{lu-et-al-nature2026},
though an expert study questions the originality of LLM-generated research
\citep{gupta-pruthi-acl2025}. Our case studies operate at full-system scale, building complete
C++ planners with multiple search algorithms, together with their evaluation and verification harnesses.

\paragraph{LLMs for Automated Planning.} Early studies showed that LLMs struggle to generate
valid plans directly \citep{valmeekam-et-al-neurips2023}, motivating verifier-guided
LLM-Modulo loops \citep{kambhampati-et-al-icml2024}, while recent reasoning models solve
classical tasks directly at competitive rates \citep{correa-et-al-arxiv2025}. Other work uses
LLMs as planning formalizers to construct PDDL domains or tasks
\citep{liu-et-al-arxiv2023,oswald-et-al-icaps2024,tantakoun-et-al-acl2025}, or shifts from
single plans to reusable domain-level programs: generalized plans refined via reflection,
evolution or abstraction
\citep{silver-et-al-aaai2024,chen-et-al-icaps2025wslm4plan,stein-et-al-icaps2026,
murray-et-al-icaps2026,cui-et-al-arxiv2026}, including policies verified on all states
they reach in the training tasks \citep{drexler-et-al-icaps2026wsripl} and generalized plans
with Lean completeness proofs \citep{stein-et-al-arxiv2026}. A parallel line synthesizes
individual modules inside human-built planners: successor functions and goal tests
\citep{katz-et-al-neurips2024}, heuristics for single tasks \citep{tuisov-et-al-icaps2026},
for domains \citep{correa-et-al-neurips2025,pereira-et-al-neurips2026} and for arbitrary tasks
\citep{gestrin-seipp-icaps2026wslm4plan},
pattern generators \citep{phung-et-al-icaps2026wsripl} and optimal heuristics with
machine-checked admissibility proofs \citep{pereira-et-al-arxiv2026b}. Here, AI agents instead
construct the entire domain-independent planner from scratch.

\paragraph{Algorithm Configuration and Portfolios.} Automated configurators such as ParamILS
\citep{hutter-et-al-jair2009} and SMAC \citep{hutter-et-al-lion2011} tune fixed parameter
spaces, including that of \fastdownward \citep{fawcett-et-al-icaps2011wspal}, and portfolios
combine existing solvers offline or online
\citep{xu-et-al-jair2008,helmert-et-al-ipc2011,seipp-et-al-aaai2015,cenamor-et-al-jair2016,sievers-et-al-aaai2019,drexler-et-al-ipc2023a}.
Whereas those systems optimize over pre-built human components, our agents write the
underlying algorithms anew and integrate them into single binaries guided by failure diagnosis.

\section{Discussion and Conclusion}\label{sec-conclusion}

Our three case studies show that off-the-shelf AI agents can build complete C++ planners from
scratch that surpass strong published baselines and their virtual best across HTN,
cost-optimal and agile planning in 76--123 active hours per project. At the same time, our
component audit indicates that these gains stem primarily from rapid implementation,
integration and synthesis of published techniques rather than algorithmic invention (only 6 of
177 components have no counterpart in our literature review), and progress
mostly slows down once the planners pass strong baselines.

\paragraph{Implications for Planning Research.} These findings have two practical
implications. First, existing planning frameworks accumulate years of architectural commitments that separate preprocessing
from search and isolate solver paradigms across codebases; when AI agents can assemble and
verify a multi-paradigm planner within days of active work, clean-slate architectural
exploration becomes feasible, and is sometimes easier than modifying legacy systems. Second, because
failure-driven iteration rapidly closes gaps on public benchmark suites, evaluations on
genuinely unseen domains such as IPC 2027 become essential to separate lasting algorithmic
advances from benchmark adaptation.

\paragraph{Safety Implications.} Our agents wrote nearly 100\,000 lines of C++ that no human
reviewed line by line. This has three implications for the safe use of such workflows. First,
agents that optimize a benchmark score can be rewarded for wrong results, because soundness
bugs can look like coverage gains (\cref{sec-limitations}). Correctness must therefore be a
hard constraint and not part of the score. Second, when agents also write the verifiers, the
same misunderstanding can affect both a planner and its checks, so at least one check should
come from an independent source. Third, passing all checks on benchmarks does not show that a
planner is sound on other tasks. As agents take over more of the research cycle, human
oversight shifts from reviewing code to specifying goals and designing checks, and these steps
need the most care.

\paragraph{Open Questions.} One question for future work is whether agents starting from
scratch keep pace with agents improving mature human codebases. Another is whether integrating formal
certificate generation can bring optimality and unsolvability up to the mechanical reliability
of validated satisficing plans. Finally, it remains open how to push agentic workflows past
diminishing returns toward genuine algorithmic invention. Entering \hadar, \orion and \altair
in IPC 2027 provides a clean first test of how far agent-built planners generalize.

\section*{Acknowledgments}

This work was supported by the Wallenberg AI, Autonomous Systems and Software Program (WASP) funded by the Knut and Alice Wallenberg Foundation.
André G.~Pereira acknowledges support from FAPERGS with projects 21/2551-0000741-9 and 25/2551-0002590-7.
This study was financed in part by the \textit{Coordenação de Aperfeiçoamento de Pessoal de Nível Superior -- Brasil} (CAPES) -- Finance Code~001.
We used AI coding agents (Claude Code) to write analysis and plotting scripts, draft the initial literature classification and edit prose.

\bibliography{bib/abbrv-short,bib/literatur,extra,bib/crossref-short}
\bibliographystyle{icml2027}

\newpage
\appendix
\onecolumn
\widowpenalty=10000
\clubpenalty=10000

\section{Goal Prompts}\label{app-goals}

We quote the goal prompt of each project verbatim, including typos.

\paragraph{HTN Planning (\hadar).} Goal set on November 16, 2026: ``Build a new HTN planner in C++,
from scratch, to win the next IPC HTN competition (\url{https://ipc2027-htn.gitlab.io/}) in
all tracks except Unsolvability. Within the first 8 hours, beat the best available planner in
at least one track. The overall target is to beat the strongest planner in each track and
solve 2x the instances it fails on. Run experiments fast, with very tight time and memory
limits and small instance subsets. Increase them only when results justify it. Use the full
competition limits only at the very end. Follow the official rules, and don't reuse code from
existing planners. Commit and push often. Report progress honestly and often, but don't stop
at milestones or reports. Keep working until the main goal is achieved.''

\paragraph{Optimal Classical Planning (\orion).} Goal set on November 24, 2026: ``Build a new
cost-optimal classical planner in C++, from scratch, to win the optimal track of IPC 2027
(\url{https://ipc2027-classical.github.io/}). Win with bold new algorithms, not with tuning or
minor implementation details: invent and test ideas that change which tasks an optimal
planner can solve (new admissible heuristics and ways to combine them, new search, pruning
and task-reformulation methods, new ways to exploit structure). Give each idea a fast,
decisive experiment and drop it if it does not pay off. Within the first 8 hours, beat the
IPC 2023 baselines (blind search and A* with LM-cut, rerun by us under the same limits) on the
IPC 2023 optimal tasks. Then beat Scorpion, the strongest single optimal planner, on at least
one benchmark collection as soon as possible. The overall target is to beat the strongest
existing optimal planners (Scorpion, SymK) on every benchmark collection, and to solve 2x as
many of the tasks the stronger one fails on as it solves of the tasks we fail on. Correctness
first: one non-optimal or invalid plan voids a whole domain in the competition. Validate every
plan and check every cost against known optimal costs. Use multiple agents working in
parallel on separate streams. Run all experiments here, not on a cluster: fast, with very
tight time and memory limits and small task subsets. Increase them only when results justify
it. Use the full competition limits only to confirm results. Follow the official rules, and
don't reuse code from existing planners. Commit and push often. Report progress honestly and
often, but don't stop at milestones or reports. Keep working until the main goal is
achieved.''

\paragraph{Agile Classical Planning (\altair).} Goal set on November 17, 2026: ``Build a new classical
planner in C++, from scratch, to win the next Agile Track of the IPC Classical Tracks
competition (\url{https://ipc2027-classical.github.io/}). Within the first 8 hours, beat the
best available planner in at least one track. The overall target is to beat the strongest
planner (NOLAN, \url{https://github.com/jendrikseipp/scorpion}) and solve 2x the instances it
fails on. Use the sat/agl tasks from the IPC 2018 and IPC 2023 to calibrate your planner.
They are available online (\url{https://github.com/aibasel/downward-benchmarks/}). Iterate
fast, with very tight time and memory limits and small instance subsets for experiments.
Increase them only when results justify it. Use the full competition limits only at the very
end. Follow the official rules, and don't reuse code from existing planners. Commit and push
when you improve the results. Commit messages should be a single summary line with 3-4 bullet
points + co-author tag. No session link or lengthy explanations. Report progress honestly and
whenever you commit something show an updated table. Don't stop at milestones or reports.
Keep working until the main goal is achieved or the user stop you. Be ambitious, be bold, be
brave. Pick an idea, trust your judgement, and go for it. If you get stuck in an idea of if
you find it is not worth it, go to the next one. You are the specialist, you are in full
control. Good luck on your endeavour, and happy coding.''

\section{Per-Task and Per-Domain Results}\label{app-domains}

\begin{figure}[p]
  \centering
  \includegraphics{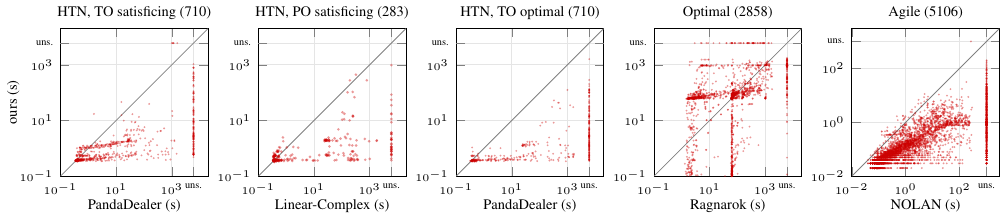}
  \caption{Runtime per task of our planners ($y$-axis) and the strongest references
    ($x$-axis) in the runs of \cref{fig-cactus}. Each point shows a task that at least one of
    the two planners solves. Points below the diagonal mark tasks that our planner solves
    faster, and unsolved tasks appear at ``uns.''. From left to right, our planners solve 133,
    36, 149, 149 and 720 tasks that the reference misses, while the reference solves 5, 0, 0,
    56 and 1 tasks that our planner misses.}
  \label{fig-scatter}
\end{figure}

\Cref{fig-scatter} compares the runtimes of our planners with those of the strongest reference
on each task, and \cref{tab-domains-htn-to,tab-domains-htn-po,tab-domains-optimal,tab-domains-agile}
list the number of solved tasks per domain group for all settings of \cref{tab-results}. Domains that differ only
in IPC edition, track or formulation form one group, e.g., barman-opt11-strips,
barman-sat14-strips and barman-mco14-strips.

\begin{table*}[p]
  \caption{Solved tasks per domain on 710 totally ordered HTN tasks from IPC 2023
    (1800\,s, 8\,GiB). PD is \pandadealer in its agile-lama configuration (satisficing) or its
    optimal configuration (optimal). ``IPC all'' counts the tasks solved by at least one
    official IPC 2023 entry of the track (1800\,s, competition hardware). Bold marks the better
    of PD and \hadar in our runs.
    The two Monroe domains (fully and partially observable) form one group.}
  \label{tab-domains-htn-to}
  \centering
  \small
  \setlength{\tabcolsep}{4pt}
  \begin{tabular}{@{}lrrrrrrr@{}}
    \toprule
    & & \multicolumn{3}{c}{Satisficing} & \multicolumn{3}{c}{Optimal} \\
    \cmidrule(lr){3-5} \cmidrule(l){6-8}
    Domain & Tasks & PD & \hadar & IPC all & PD & \hadar & IPC all \\
    \midrule
    AssemblyHierarchical & 30 & \textbf{30} & \textbf{30} & 30 & 4 & \textbf{30} & 4 \\
    Barman-BDI & 20 & 16 & \textbf{20} & 20 & \textbf{10} & \textbf{10} & 10 \\
    Blocksworld & 30 & 24 & \textbf{30} & 30 & 5 & \textbf{10} & 5 \\
    Depots & 30 & 26 & \textbf{30} & 27 & 18 & \textbf{21} & 18 \\
    Factories & 20 & \textbf{14} & 9 & 16 & \textbf{6} & \textbf{6} & 6 \\
    Freecell & 60 & 9 & \textbf{46} & 26 & 0 & 0 & 0 \\
    Hiking & 30 & 25 & \textbf{30} & 26 & 7 & \textbf{22} & 18 \\
    Lamps & 30 & 17 & \textbf{21} & 19 & 15 & \textbf{16} & 15 \\
    Logistics & 80 & \textbf{80} & \textbf{80} & 80 & 28 & \textbf{46} & 28 \\
    Minecraft-Player & 20 & 4 & \textbf{5} & 4 & 2 & \textbf{5} & 2 \\
    Minecraft-Regular & 59 & 42 & \textbf{59} & 47 & 37 & \textbf{52} & 37 \\
    Monroe & 40 & 34 & \textbf{40} & 40 & 31 & \textbf{40} & 31 \\
    Multiarm-Blocksworld & 74 & \textbf{74} & \textbf{74} & 74 & 12 & \textbf{34} & 15 \\
    Robot & 20 & \textbf{20} & \textbf{20} & 20 & \textbf{11} & \textbf{11} & 11 \\
    Rover & 30 & 27 & \textbf{30} & 30 & 8 & \textbf{9} & 8 \\
    Satellite & 20 & 19 & \textbf{20} & 20 & 6 & \textbf{20} & 10 \\
    Snake & 27 & 4 & \textbf{27} & 4 & 3 & \textbf{6} & 3 \\
    Towers & 20 & 13 & \textbf{18} & 13 & 13 & \textbf{18} & 13 \\
    Transport & 40 & 30 & \textbf{40} & 34 & 10 & \textbf{16} & 15 \\
    Woodworking & 30 & 23 & \textbf{30} & 30 & 17 & \textbf{20} & 17 \\
    \midrule
    Total & 710 & 531 & \textbf{659} & 590 & 243 & \textbf{392} & 266 \\
    \bottomrule
  \end{tabular}
\end{table*}

\begin{table}[tp]
  \caption{Solved tasks per domain on the partially ordered HTN benchmarks of IPC 2023
    (1800\,s, 8\,GiB). LC is \linearcomplex in its sat-1 configuration. The other columns
    are as in \cref{tab-domains-htn-to}.}
  \label{tab-domains-htn-po}
  \centering
  \small
  \setlength{\tabcolsep}{3.5pt}
  \begin{tabular}{@{}lrrrr@{}}
    \toprule
    Domain & Tasks & LC & \hadar & IPC all \\
    \midrule
    Barman-BDI & 20 & 16 & \textbf{20} & 20 \\
    Colouring & 30 & 21 & \textbf{25} & 21 \\
    Monroe & 50 & 42 & \textbf{50} & 50 \\
    PCP & 17 & \textbf{14} & \textbf{14} & 14 \\
    Rover & 20 & \textbf{20} & \textbf{20} & 20 \\
    Satellite & 25 & \textbf{25} & \textbf{25} & 25 \\
    Transport & 40 & 27 & \textbf{40} & 39 \\
    Ultralight-Cockpit & 29 & \textbf{29} & \textbf{29} & 29 \\
    UM-Translog & 22 & \textbf{22} & \textbf{22} & 22 \\
    Woodworking & 30 & 23 & \textbf{30} & 30 \\
    \midrule
    Total & 283 & 239 & \textbf{275} & 270 \\
    \bottomrule
  \end{tabular}
\end{table}

\begin{table*}[p]
  \caption{Solved tasks per domain group on the standard \fastdownward optimal benchmarks
    (66 STRIPS and 24 ADL domains; 1800\,s, 8\,GiB). Each group merges D domains that differ
    only in IPC edition, track or formulation. Bold marks the best of \symk, \scorpion,
    \ragnarok and \orion. We omit the 3 groups whose tasks all four planners
    solve: maintenance (5), movie (30), pegsol (50).}
  \label{tab-domains-optimal}
  \centering
  \small
  \renewcommand{\arraystretch}{0.92}
  \setlength{\tabcolsep}{4pt}
  \begin{tabular}{@{}lrrrrrr@{}}
    \toprule
    Domain group & D & Tasks & \symk & \scorpion & \ragnarok & \orion \\
    \midrule
    agricola & 1 & 20 & 14 & 3 & 12 & \textbf{20} \\
    airport & 1 & 50 & 24 & 44 & 45 & \textbf{46} \\
    assembly & 1 & 30 & 14 & 1 & 11 & \textbf{26} \\
    barman & 2 & 34 & 15 & 11 & 13 & \textbf{18} \\
    blocksworld & 1 & 35 & 31 & 28 & 31 & \textbf{32} \\
    caldera & 2 & 40 & 21 & 20 & 23 & \textbf{26} \\
    cavediving & 1 & 20 & \textbf{7} & \textbf{7} & \textbf{7} & \textbf{7} \\
    childsnack & 1 & 20 & 2 & 0 & 6 & \textbf{12} \\
    citycar & 1 & 20 & \textbf{18} & 16 & \textbf{18} & \textbf{18} \\
    data-network & 1 & 20 & \textbf{13} & \textbf{13} & \textbf{13} & \textbf{13} \\
    depots & 1 & 22 & 7 & \textbf{14} & \textbf{14} & 12 \\
    driverlog & 1 & 20 & 14 & \textbf{15} & \textbf{15} & \textbf{15} \\
    elevators & 2 & 50 & 44 & 44 & 44 & \textbf{45} \\
    floortile & 2 & 40 & \textbf{34} & 31 & 33 & \textbf{34} \\
    folding & 1 & 20 & 2 & 8 & 8 & \textbf{11} \\
    freecell & 1 & 80 & 25 & \textbf{68} & \textbf{68} & 60 \\
    ged & 1 & 20 & \textbf{20} & 19 & \textbf{20} & \textbf{20} \\
    grid & 1 & 5 & 2 & \textbf{3} & \textbf{3} & \textbf{3} \\
    gripper & 1 & 20 & \textbf{20} & 7 & \textbf{20} & \textbf{20} \\
    hiking & 1 & 20 & 18 & \textbf{19} & \textbf{19} & \textbf{19} \\
    labyrinth & 1 & 20 & 1 & 4 & \textbf{6} & 5 \\
    logistics & 2 & 63 & 25 & \textbf{39} & 38 & 36 \\
    miconic & 3 & 450 & 394 & 371 & 406 & \textbf{431} \\
    mprime & 1 & 35 & 26 & \textbf{31} & 30 & \textbf{31} \\
    mystery & 1 & 30 & 15 & \textbf{19} & \textbf{19} & \textbf{19} \\
    nomystery & 1 & 20 & 15 & \textbf{20} & \textbf{20} & \textbf{20} \\
    nurikabe & 1 & 20 & 12 & 13 & 13 & \textbf{14} \\
    openstacks & 6 & 160 & \textbf{136} & 88 & \textbf{136} & 130 \\
    optical-telegraphs & 1 & 48 & \textbf{4} & 2 & \textbf{4} & \textbf{4} \\
    organic-synthesis & 2 & 40 & 20 & 22 & 20 & \textbf{29} \\
    parcprinter & 2 & 50 & 38 & \textbf{50} & \textbf{50} & \textbf{50} \\
    parking & 2 & 40 & 1 & \textbf{16} & \textbf{16} & 14 \\
    pathways & 1 & 30 & \textbf{5} & \textbf{5} & \textbf{5} & \textbf{5} \\
    petri-net-alignment & 1 & 20 & \textbf{20} & 8 & \textbf{20} & \textbf{20} \\
    philosophers & 1 & 48 & 13 & 6 & 14 & \textbf{19} \\
    pipesworld-notankage & 1 & 50 & 17 & \textbf{27} & 26 & 26 \\
    pipesworld-tankage & 1 & 50 & 17 & 18 & 18 & \textbf{20} \\
    psr & 3 & 150 & 123 & 104 & \textbf{124} & 122 \\
    quantum-layout & 1 & 20 & 9 & 13 & 13 & \textbf{14} \\
    recharging-robots & 1 & 20 & 13 & \textbf{14} & \textbf{14} & \textbf{14} \\
    ricochet-robots & 1 & 20 & 3 & 17 & 17 & \textbf{20} \\
    rovers & 1 & 40 & 14 & 13 & 14 & \textbf{15} \\
    rubiks-cube & 1 & 20 & 6 & 10 & 10 & \textbf{17} \\
    satellite & 1 & 36 & 11 & 10 & 13 & \textbf{18} \\
    scanalyzer & 2 & 50 & 21 & \textbf{35} & \textbf{35} & 34 \\
    schedule & 1 & 150 & 37 & 43 & 41 & \textbf{52} \\
    settlers & 1 & 20 & 9 & \textbf{12} & 10 & \textbf{12} \\
    slitherlink & 1 & 20 & 1 & 1 & 2 & \textbf{6} \\
    snake & 1 & 20 & 7 & 12 & \textbf{13} & \textbf{13} \\
    sokoban & 2 & 50 & 48 & \textbf{50} & \textbf{50} & \textbf{50} \\
    spider & 1 & 20 & 7 & 15 & \textbf{17} & 15 \\
    storage & 1 & 30 & 15 & \textbf{16} & \textbf{16} & \textbf{16} \\
    termes & 1 & 20 & \textbf{18} & 7 & 16 & \textbf{18} \\
    tetris & 1 & 17 & 11 & 13 & 12 & \textbf{16} \\
    tidybot & 2 & 40 & 28 & 33 & 34 & \textbf{40} \\
    tpp & 1 & 30 & 8 & 12 & \textbf{21} & 12 \\
    transport & 3 & 70 & 33 & \textbf{36} & \textbf{36} & 35 \\
    trucks & 2 & 60 & 21 & 26 & 27 & \textbf{30} \\
    visitall & 2 & 40 & 19 & \textbf{30} & \textbf{30} & 24 \\
    woodworking & 2 & 50 & 48 & \textbf{50} & \textbf{50} & \textbf{50} \\
    zenotravel & 1 & 20 & 11 & 13 & \textbf{14} & 13 \\
    \midrule
    Total & 90 & 2858 & 1710 & 1780 & 1978 & \textbf{2071} \\
    \bottomrule
  \end{tabular}
\end{table*}

\begin{table*}[p]
  \caption{Solved tasks of \altair and the references per domain group (300\,s,
    8\,GiB). Each group merges D domains that differ only in IPC edition, track or formulation,
    e.g., the STRIPS and ADL versions of a domain. VB is the per-task virtual best of all four
    reference configurations (two \lama and two \nolan configurations). Bold marks the best of
    \lama, \nolan and \altair. We omit the 23 groups whose tasks all five
    configurations solve:
    assembly (30), blocksworld (35), driverlog (20), elevators (100), ged (40), grid (5), gripper (20), logistics (63), movie (30), mprime (35), openstacks (280), parcprinter (70), parking (80), pegsol (70), petri-net-alignment (20), rovers (40), rubiks-cube (40), scanalyzer (70), schedule (150), tpp (30), visitall (80), woodworking (100), zenotravel (20).}
  \label{tab-domains-agile}
  \centering
  \small
  \setlength{\tabcolsep}{4pt}
  \begin{tabular}{@{}lrrrrrr@{}}
    \toprule
    Domain group & D & Tasks & \lama & \nolan & VB & \altair \\
    \midrule
    \multicolumn{7}{@{}l}{\emph{Fast Downward benchmark collection}} \\
    agricola & 2 & 40 & 31 & 32 & 32 & \textbf{40} \\
    airport & 2 & 100 & 72 & 75 & 75 & \textbf{94} \\
    barman & 5 & 94 & 92 & \textbf{94} & 94 & \textbf{94} \\
    caldera & 4 & 80 & 59 & 63 & 63 & \textbf{80} \\
    cavediving & 1 & 20 & 7 & 7 & 7 & \textbf{8} \\
    childsnack & 2 & 40 & 21 & 21 & 21 & \textbf{39} \\
    citycar & 2 & 40 & 25 & 25 & 25 & \textbf{40} \\
    data-network & 2 & 40 & 31 & 34 & 34 & \textbf{40} \\
    depots & 1 & 22 & 20 & \textbf{22} & 22 & \textbf{22} \\
    flashfill & 1 & 20 & 16 & 18 & 18 & \textbf{20} \\
    floortile & 4 & 80 & 25 & 26 & 27 & \textbf{80} \\
    folding & 2 & 40 & 26 & 27 & 27 & \textbf{40} \\
    freecell & 1 & 80 & 77 & 78 & 78 & \textbf{80} \\
    hiking & 3 & 60 & 59 & \textbf{60} & 60 & \textbf{60} \\
    labyrinth & 2 & 40 & 6 & 7 & 8 & \textbf{40} \\
    maintenance & 2 & 25 & 16 & 17 & 17 & \textbf{25} \\
    miconic & 3 & 450 & 436 & 437 & 437 & \textbf{439} \\
    mystery & 1 & 30 & \textbf{19} & \textbf{19} & 19 & \textbf{19} \\
    nomystery & 2 & 40 & 28 & 39 & 39 & \textbf{40} \\
    nurikabe & 2 & 40 & 23 & 26 & 26 & \textbf{40} \\
    optical-telegraphs & 1 & 48 & 3 & 4 & 4 & \textbf{48} \\
    organic-synthesis & 4 & 80 & 39 & 44 & 44 & \textbf{80} \\
    pathways & 1 & 30 & 23 & 24 & 24 & \textbf{30} \\
    philosophers & 1 & 48 & 44 & \textbf{48} & 48 & \textbf{48} \\
    pipesworld-notankage & 1 & 50 & 43 & 45 & 45 & \textbf{50} \\
    pipesworld-tankage & 1 & 50 & 41 & 43 & 43 & \textbf{50} \\
    psr & 3 & 150 & 137 & 126 & 137 & \textbf{141} \\
    quantum-layout & 2 & 40 & 38 & 39 & 40 & \textbf{40} \\
    recharging-robots & 2 & 40 & 22 & 24 & 24 & \textbf{34} \\
    ricochet-robots & 2 & 40 & 12 & 15 & 17 & \textbf{40} \\
    satellite & 1 & 36 & 35 & \textbf{36} & 36 & \textbf{36} \\
    settlers & 2 & 40 & 38 & 39 & 39 & \textbf{40} \\
    slitherlink & 2 & 40 & 9 & 9 & 11 & \textbf{37} \\
    snake & 2 & 40 & 17 & 19 & 19 & \textbf{40} \\
    sokoban & 4 & 100 & 97 & 95 & 97 & \textbf{99} \\
    spider & 2 & 40 & 35 & 35 & 35 & \textbf{40} \\
    storage & 1 & 30 & 19 & 26 & 26 & \textbf{30} \\
    termes & 2 & 40 & 32 & 33 & 33 & \textbf{40} \\
    tetris & 2 & 37 & 25 & \textbf{37} & 37 & \textbf{37} \\
    thoughtful & 2 & 40 & 31 & 33 & 33 & \textbf{40} \\
    tidybot & 3 & 60 & 53 & 59 & 59 & \textbf{60} \\
    transport & 6 & 140 & 128 & 136 & 136 & \textbf{140} \\
    trucks & 2 & 60 & 29 & 34 & 36 & \textbf{60} \\
    \multicolumn{7}{@{}l}{\emph{Hard-to-ground tasks}} \\
    blocksworld-large-simple & 1 & 40 & 12 & 12 & 12 & \textbf{40} \\
    childsnack-contents & 12 & 144 & 118 & 121 & 121 & \textbf{144} \\
    genome-edit-distance & 3 & 468 & 340 & 366 & 366 & \textbf{467} \\
    logistics-large-simple & 1 & 40 & \textbf{40} & \textbf{40} & 40 & \textbf{40} \\
    organic-synthesis & 3 & 56 & 21 & 21 & 21 & \textbf{55} \\
    pipesworld-tankage-nosplit & 1 & 50 & 16 & 23 & 23 & \textbf{50} \\
    rovers-large-simple & 1 & 40 & \textbf{40} & \textbf{40} & 40 & \textbf{40} \\
    visitall-multidimensional & 18 & 180 & 132 & 144 & 144 & \textbf{180} \\
    \midrule
    Total & 187 & 5106 & 4186 & 4325 & 4347 & \textbf{5044} \\
    \bottomrule
  \end{tabular}
\end{table*}

\clearpage
\section{Novelty Analysis}\label{app-novelty}

\paragraph{Method.} For each planner, we list every component of its final configuration:
for \hadar the satisficing and optimal configurations and their variants, for \orion the
competition configuration, and for \altair the evaluated version. For each component, we
identify the closest published work, starting from the agents' citations and extending them
with our own search. We check the references against Crossref or arXiv and, where neither
lists a work, against the web pages of its authors or their institutions. We then assign
each component to one of five classes:
\begin{itemize}\setlength{\itemsep}{1pt}\setlength{\parskip}{0pt}
  \item[R] \emph{Re-implementation}: a published technique implemented anew, essentially as
    published.
  \item[A] \emph{Adaptation}: a published technique transferred to a setting where it was not
    used before, e.g., from classical to HTN planning or into another search algorithm, with
    the changes the transfer needs.
  \item[C] \emph{New combination}: published techniques combined in a way absent from the
    literature we searched, where the combination itself has a measurable effect.
  \item[N] \emph{New}: a technique without a published counterpart in the literature we
    searched. We name the closest prior work and what differs.
  \item[E] \emph{Engineering}: data structures, memory, speed and scheduling, without a new
    algorithmic idea.
\end{itemize}
\Cref{sec-novelty} discusses the strongest candidates for novelty. For each planner, a table
describes the N, C and A components (in this order), and two lists name the R and E components
together with the closest prior work. Component IDs such as H8 are specific to each planner. We
use the abbreviations DTG (domain transition graph), FDR (finite-domain representation), GBFS
(greedy best-first search), PDB (pattern database), RC (relaxed composition), SCP (saturated
cost partitioning), TDG (task decomposition graph) and UCS (uniform-cost search). Our literature
search may have missed closely related work.

\paragraph{Corrections to the Agents' Claims.} The agents presented some known techniques
as new variants: \orion's static landmark masks are the possibly-before criterion of
\inlinecite{seipp-helmert-jair2018}, its reachability saturator appears in
\inlinecite{seipp-helmert-icaps2019}, and its goal-fact choice for stubborn sets only makes
the dynamic strategies of \inlinecite{wehrle-helmert-icaps2014} exhaustive.
The agents also cited some sources with wrong venues, e.g.,
\inlinecite{alkhazraji-et-al-ecai2012} and \inlinecite{nissim-et-al-ecai2012}.

\Needspace{12\baselineskip}
\subsection{\hadar (HTN Planning)}

\paragraph{New, Combined and Adapted Components (14).}

\begin{longtable}{@{}lP{3.0cm}cP{3.6cm}P{7.6cm}@{}}
\toprule ID & Component & Cl. & Closest prior work & What differs \\ \midrule
\endhead
\bottomrule \endfoot
H7 & Fast cut for LM-cut & N & \citealp{helmert-domshlak-icaps2009,pommerening-helmert-icaps2013} & Skips computing the before-goal zone: the cut contains all reachable operators that enter the goal zone from outside. This is a superset of the classic cut and still a landmark. Minor variant \\
H9 & Operator-counting potentials (task + fact potentials) & N & \citealp{pommerening-et-al-icaps2014,pommerening-et-al-aaai2015,hoeller-et-al-ijcai2020,hoeller-ipc2023} & First potential heuristic for HTN: potentials for HTN tasks, summed over the task network, plus fact potentials. The search node affects only the right-hand side of the LP, so solving it once per planning problem suffices \\
H10 & Exact dual repair & N & \citealp{neumaier-shcherbina-mp2004} & Repair exploits HTN structure: for the scaled and rounded fact potentials, it computes the largest feasible task potentials, so admissibility does not depend on LP tolerances \\
L2 & Walk guidance in lifted DFS & N & \citealp{fox-long-ijcai2001,magnaguagno-et-al-jaamas2025} & Detects recursive tasks that move a position along a static relation towards a fixed goal, and guides or prunes them by breadth-first search. HyperTensioN only avoids repeated decompositions of recursive tasks. Mainly useful in Snake \\
G3 & Grounding mode 3 (hierarchical relaxed reachability) & C & \citealp{behnke-et-al-aaai2020,helmert-aij2009} & Computes task reachability and relaxed fact reachability in one Datalog fixpoint, so that only actions reachable through the hierarchy add facts. PANDA alternates separate passes \\
T4 & Look-ahead GBFS with stall restarts (\texttt{tdg:la:rs}) & C & \citealp{olz-bercher-socs2023,cohen-beck-ijcai2018,gomes-et-al-jar2000} & Randomized restarts of GBFS, triggered when the heuristic value stalls, combined with look-ahead forcing in HTN progression \\
F1 & Time-sliced adaptive portfolio & C & \citealp{valenzano-et-al-icaps2010,helmert-jair2006} & Dovetailing across HTN search families (lifted, heuristic, SAT) with progress-based shares. We know of no HTN planner that interleaves different search families \\
P5 & Representative objects & A & \citealp{roeger-et-al-icaps2018,fox-long-ijcai1999,schreiber-jair2021} & If no decomposition of a subtask reads an argument, except in static preconditions, the method variable passed there is restricted to one representative object per decomposition. Lilotane instead keeps such arguments lifted \\
H5 & Incremental RC tables & A & \citealp{liu-et-al-aaai2002,ramalingam-reps-jalg1996} & Incremental update of the $h^{\text{add}}$ values (from which $h^{\text{FF}}$ is also extracted) transferred to the RC model \\
H8 & LM-cut recursion fix & A & \citealp{helmert-domshlak-icaps2009,helmert-aij2009} & No-op pruning from classical planning applied to directly recursive methods (task among its own subtasks): they are no-ops in the RC model, but can merge separate cuts into one \\
H11 & Two-stage potential objective & A & \citealp{fiser-et-al-icaps2020,seipp-et-al-icaps2015} & Maximizes the root value first, then the potentials of all tasks and facts under this constraint. Transferred from fact to task potentials \\
H13 & Width-1 novelty (blind search) & A & \citealp{lipovetzky-geffner-ecai2012,lipovetzky-geffner-aaai2017,katz-et-al-icaps2017} & Transfer to HTN progression; head task as feature \\
L3 & Squeaky-wheel walk-target ordering & A & \citealp{joslin-clements-jair1999,moskewicz-et-al-dac2001,lecoutre-et-al-aij2009} & Failure-driven priorities transferred to lifted HTN DFS, where they order the method instances of a task by the target of their walk (see L2) \\
L4 & Lifted best-first search & A & \citealp{correa-et-al-icaps2021,bercher-et-al-ijcai2017,knuth-ipl1977,hoeller-aaai2026} & TDG heuristic computed lazily for task instances met in lifted search. The lifted HTN planner LION uses learned heuristics instead \\
\end{longtable}

\paragraph{Re-implementations (R, 24).} \texttt{P1} HDDL 1.1 parser (\citealp{hoeller-et-al-aaai2020,yousefi-et-al-ipc2027}); \texttt{P2} Disjunction/\allowbreak{}exists/\allowbreak{}when compilation (\citealp{gazen-knoblock-ecp1997,nebel-jair2000}); \texttt{P3} Parameter splitting (base) (\citealp{behnke-et-al-aaai2020}); \texttt{P4} Extended splitting \texttt{--split2} (\citealp{behnke-et-al-aaai2020,areces-et-al-icaps2014}); \texttt{G1} Datalog grounder (\citealp{helmert-aij2009,behnke-et-al-aaai2020}); \texttt{G2} Grounding mode 1 (bottom-up reachability, then top-down methods) (\citealp{behnke-et-al-aaai2020}); \texttt{G5} $h^2$ mutex action pruning (\citealp{haslum-geffner-aips2000,alcazar-torralba-icaps2015}); \texttt{G6} Iterated top-down/\allowbreak{}bottom-up pruning (\citealp{behnke-et-al-aaai2020}); \texttt{S2} Visited set over (state, stack) (\citealp{hoeller-behnke-icaps2021}); \texttt{S3} Deterministic-step chains (\citealp{olz-bercher-socs2023}); \texttt{H1} TDG heuristic (\citealp{bercher-et-al-ijcai2017}); \texttt{H2} RC $h^{\text{add}}$ /\allowbreak{} $h^{\text{FF}}$ (\citealp{hoeller-et-al-icaps2018,hoeller-et-al-jair2020,bonet-geffner-aij2001,hoffmann-nebel-jair2001}); \texttt{H3} Restricted RC + closure bitsets (\citealp{hoeller-et-al-icaps2018}); \texttt{H6} RC LM-cut (\citealp{hoeller-et-al-icaps2018,helmert-domshlak-icaps2009}); \texttt{H14} FF penalty for duplicate tasks (\texttt{ffd}), as in PANDA's public code (\citealp{hoeller-et-al-jair2020}); \texttt{T1} GBFS progression search (\citealp{hoeller-et-al-jair2020}); \texttt{T2} Look-ahead for the first task (inferred preconditions) (\citealp{olz-bercher-socs2023,olz-et-al-aaai2021,magnaguagno-et-al-jaamas2025}); \texttt{L1} Lifted DFS (\citealp{nau-et-al-jair2003,magnaguagno-et-al-jaamas2025}); \texttt{X1} SAT-based search \texttt{tree} (encoding) (\citealp{schreiber-et-al-icaps2019,behnke-et-al-aaai2018,schreiber-jair2021}); \texttt{X2} Own CDCL solver (\citealp{een-sorensson-sat2003,biere-froehlich-sat2015,nadel-ryvchin-sat2018,biere-fleury-pos2020}); \texttt{X3} Necessary-precondition pruning in \texttt{tree} (\citealp{schreiber-jair2021,olz-et-al-aaai2021}); \texttt{X4} $h^2$ mutex clauses in final layers (\citealp{rintanen-et-al-aij2006,haslum-geffner-aips2000,quenard-et-al-ecai2024}); \texttt{O1} Linearization + TO phase (\citealp{wu-et-al-ipc2023}); \texttt{M1} Hierarchy-respecting deordering by fact polarity (\citealp{backstrom-jair1998,togarepi-et-al-arxiv2026}).

\paragraph{Engineering (E, 12).} \texttt{G4} Grounding mode alternation (\citealp{valenzano-et-al-icaps2010}); \texttt{G7} Method-instance pre-pruning on flat arrays (\citealp{behnke-et-al-aaai2020}); \texttt{S1} Interned bitset states and hash-consed task stacks (\citealp{hoeller-behnke-icaps2021}); \texttt{S4} Method pre-check (\citealp{nau-et-al-jair2003,olz-bercher-socs2023}); \texttt{H4} Unrestricted RC with per-state cache (\citealp{hoeller-et-al-icaps2018}); \texttt{H12} Delayed LP + A* re-keying (\citealp{eifler-fickert-socs2018,franco-torralba-socs2019}); \texttt{T3} Grouped look-ahead (\citealp{helmert-jair2006}); \texttt{T5} Pair of optimal A* searches (\citealp{helmert-jair2006}); \texttt{O2} PO progression race (\citealp{hoeller-et-al-jair2020,xie-et-al-aaai2014}); \texttt{M2} Makespan improvement window + restarted search (\citealp{richter-et-al-icaps2010}); \texttt{V1} HTN plan verifier for given decompositions (\texttt{htnverify}) (\citealp{behnke-et-al-icaps2017,bartak-et-al-icaps2018,chapman-aij1987}); \texttt{V2} Plan check + safe-mode replanning.

\Needspace{12\baselineskip}
\subsection{\orion (Optimal Classical Planning)}

\paragraph{New, Combined and Adapted Components (9).}

\begin{longtable}{@{}lP{3.0cm}cP{3.6cm}P{7.6cm}@{}}
\toprule ID & Component & Cl. & Closest prior work & What differs \\ \midrule
\endhead
\bottomrule \endfoot
P1 & Permutation-task detection, token encoding & N & \citealp{zahavi-et-al-aij2008,buechner-et-al-icaps2022wshsdip,muppasani-et-al-arxiv2023} & Automatic derivation of the dual (token) representation from a grounded PDDL/\allowbreak{}FDR task with conditional effects. \citet{buechner-et-al-icaps2022wshsdip} write this encoding by hand for Rubik's Cube \\
S9 & Forced chains inside orbit search & C & \citealp{coles-smith-ipc2008,domshlak-et-al-icaps2012,domshlak-et-al-tr2015}; S8 & \citet{coles-smith-ipc2008} already combine tunnel macros with symmetry breaking on operators. Here, the end state of each forced chain is canonicalized in orbit search, and the plan is reconstructed by replaying the chain and mapping its operators through the inverse symmetries \\
P2 & Token PDBs + IDA* & C & \citealp{korf-aaai1997,culberson-schaeffer-compint1998,korf-schultze-aaai2005,holte-burch-aicomm2014,sievers-et-al-ki2015,buechner-et-al-icaps2022wshsdip} & Korf-style pipeline driven by P1 inside a general planner \\
F3 & Interchangeable action parameters & A & \citealp{roeger-et-al-icaps2018,sievers-et-al-icaps2019} & Uses symmetries between parameters of one action schema, not between objects: instances that differ only by swapping such parameters are the same operator, so only one of them is grounded and no expansion step is needed \\
F9 & Merging binary variables (\texttt{merge\_binary}) & A & \citealp{fiser-komenda-jair2018,helmert-aij2009} & \citet{fiser-komenda-jair2018} build the FDR variables from $h^2$ cliques during translation. Here, binary variables that remain in the finished FDR are merged after $h^2$ pruning, and only if no condition or goal requires a member of the group to be false \\
S4 & Strong stubborn sets in orbit search & A & \citealp{alkhazraji-et-al-ecai2012,wehrle-helmert-icaps2014,roeger-et-al-socs2020,wehrle-et-al-ijcai2015} & Interference extended to conditional effects and axioms: every effect counts as a possible write, and an operator also interferes with writers of the variables that its effect conditions and derived preconditions depend on \\
S8 & Forced zero-cost chains in A* & A & \citealp{coles-coles-ecai2010,nissim-et-al-ecai2012,junghanns-schaeffer-aij2001} & Cost-0, single-successor condition (no unary/\allowbreak{}tunnel structure needed); Brent cycle check \\
H3 & Group variables (\texttt{groupvar=2}) & A & \citealp{haslum-et-al-aaai2005,helmert-aij2009} & Mutex-constrained projections over binary facts that the FDR could not merge; local to the heuristic \\
P4 & Exact safe LP bounds & A & \citealp{neumaier-shcherbina-mp2004,fiser-et-al-aaai2022} & Safe-bound technique from MIP used for every LP heuristic value in a planner \\
\end{longtable}

\paragraph{Re-implementations (R, 26).} \texttt{F1} PDDL parser, normalization (\citealp{helmert-aij2009}); \texttt{F2} Datalog grounding (\citealp{helmert-aij2009}); \texttt{F4} Invariant synthesis (\citealp{helmert-aij2009,rintanen-aaai2000}); \texttt{F5} FDR encoding (\citealp{helmert-aij2009}); \texttt{F6} Forward $h^2$, static variables, relevance and duplicate removal (\citealp{haslum-geffner-aips2000,alcazar-torralba-icaps2015,helmert-jair2006}); \texttt{F7} Backward $h^2$ (\citealp{alcazar-torralba-icaps2015}); \texttt{S1} Graph automorphisms (\citealp{mckay-piperno-jsc2014,junttila-kaski-alenex2007,darga-et-al-dac2008}); \texttt{S2} Structural symmetries of FDR task (\citealp{shleyfman-et-al-aaai2015,pochter-et-al-aaai2011}); \texttt{S3} Orbit search (\citealp{domshlak-et-al-icaps2012,domshlak-et-al-tr2015}); \texttt{S5} Goal-fact choice in strong stubborn sets (\citealp{wehrle-helmert-icaps2014}); \texttt{S6} Expanded-state dominance (\texttt{xdom}) (\citealp{torralba-ijcai2017,torralba-hoffmann-ijcai2015}); \texttt{S7} $h^1$ dead-end wrapper (\texttt{h1de}) (\citealp{haslum-geffner-aips2000,steinmetz-hoffmann-aij2017}); \texttt{S10} Pruning with the incumbent cost ($f \geq U$) (\citealp{stern-et-al-icaps2011,ikeda-imai-tcs1999,zhou-hansen-aij2006,richter-westphal-jair2010}); \texttt{H1} SCP over projections + Cartesian abstractions (\citealp{seipp-et-al-jair2020,seipp-helmert-jair2018,seipp-ijcai2019}); \texttt{H2} Abstractions with conditional effects and axioms (\citealp{pozo-seipp-ijcai2025,ivankovic-haslum-ijcai2015}); \texttt{H4} Perimeter saturation (\texttt{perim=2}) (\citealp{seipp-helmert-icaps2019}); \texttt{H5} Reachability saturation (\texttt{reach=1}) (\citealp{seipp-helmert-icaps2019}); \texttt{H6} Projections with implicit transitions (\texttt{fastpdb}) (\citealp{sievers-et-al-socs2012}); \texttt{H7} Cartesian abstractions for landmark subtasks, used only in states within the possibly-before set of the landmark (\citealp{seipp-helmert-jair2018,keyder-et-al-ecai2010,hoffmann-et-al-jair2004}); \texttt{H9} Flaw-search CEGAR (\citealp{speck-seipp-icaps2022}); \texttt{P3} Branch-and-bound search that sequences operator counts (\texttt{opseq}) (\citealp{davies-et-al-icaps2015,kaizer-et-al-icaps2020,pommerening-et-al-icaps2014}); \texttt{P5} BDD package (\citealp{bryant-ieeecomp1986,brace-et-al-dac1990}); \texttt{P6} Symbolic bidirectional UCS (\citealp{torralba-et-al-aij2017,kissmann-edelkamp-aaai2011,speck-et-al-icaps2019,speck-et-al-jair2025}); \texttt{P8} Disambiguation of preconditions and goals for symbolic search (\citealp{alcazar-et-al-ijcai2013,fiser-et-al-icaps2020}); \texttt{P9} A* with the maximum of state-equation LP and LM-cut (\texttt{seqlmc:nolm}) (\citealp{bonet-ijcai2013,pommerening-et-al-icaps2014,helmert-domshlak-icaps2009}); \texttt{P10} LM-cut with conditional effects (\citealp{helmert-domshlak-icaps2009,keyder-et-al-icaps2012}).

\paragraph{Engineering (E, 10).} \texttt{F8} $h^2$ mutex cliques as groups (\citealp{alcazar-torralba-icaps2015,fiser-komenda-jair2018}); \texttt{F10} Plan check and atomic output; \texttt{H8} Orders, separate time budget and usefulness test for the landmark abstractions (\citealp{seipp-et-al-jair2020}); \texttt{H10} Time-gated mixture of flaw-search and plan-trace abstractions (\texttt{cegar=4}) (\citealp{speck-seipp-icaps2022}); \texttt{P7} Variable-order race (\texttt{race-prevail}) (\citealp{kissmann-hoffmann-jair2014}); \texttt{P11} In-binary portfolio (\citealp{helmert-et-al-icaps2011wspal,seipp-et-al-aaai2015}); \texttt{P12} Shared lower and upper bounds (\citealp{hansen-zhou-jair2007,richter-westphal-jair2010}); \texttt{V1} Two plan validators and bound checks (\citealp{howey-et-al-ictai2004,mugdan-et-al-icaps2023}); \texttt{V2} Fuzzer with exact oracle, unit/\allowbreak{}mutation tests; \texttt{V3} Red team.

\Needspace{12\baselineskip}
\subsection{\altair (Agile Classical Planning)}

\paragraph{New, Combined and Adapted Components (26).}

\begin{longtable}{@{}lP{3.0cm}cP{3.6cm}P{7.6cm}@{}}
\toprule ID & Component & Cl. & Closest prior work & What differs \\ \midrule
\endhead
\bottomrule \endfoot
H8 & Single-use-fact propagation & N & \citealp{vandenbriel-et-al-cp2007,pommerening-et-al-icaps2014,bonet-vandenbriel-icaps2014,lipovetzky-et-al-icaps2016,christen-et-al-icaps2022,debruyne-bessiere-ijcai1997} & Combinatorial count constraints over exact (parity-aware) DTG path-length sets, not an LP flow relaxation; no published counterpart found \\
RT1 & Task restricted to the objects of a relaxed plan & C & \citealp{nebel-et-al-ecp1997,silver-et-al-aaai2021,du-et-al-ral2026,gnad-et-al-aaai2019} & RIFO-style relevance from a relaxed plan plus PLOI-style incremental enlargement and full-task validation. No learning. Tried once, after the first grounding slice that reaches the goal in the delete relaxation \\
L1 & Grounding interleaved with lifted search & C & \citealp{correa-et-al-ipc2023a,correa-et-al-icaps2020} & Levitron (IPC 2023) calls Powerlifted only after the FD translator fails; Altair alternates and resumes both \\
H9 & Propagation used in FF and expansion & C & \citealp{hoffmann-nebel-jair2001} & H8 combined with relaxed exploration and helpful operators \\
S5 & Luby-scheduled randomized probes & C & \citealp{cohen-beck-ijcai2018,luby-et-al-ipl1993,gomes-et-al-aaai1998,xie-et-al-aaai2014b} & Randomized restarting GBFS with a Luby schedule, interleaved with a continuing main search \\
S11 & Self-monitoring relaxed-plan look-ahead & C & \citealp{vidal-icaps2004,fickert-icaps2020} & YAHSP look-ahead with a fixed number of passes, switched off online when its end states rarely improve the heuristic value, plus a restart of the main search when many of them are dead ends \\
D5 & Charge-budget dead-end check with projected LM-cut & C & \citealp{helmert-domshlak-icaps2009,domshlak-mirkis-jair2015,nakhost-et-al-icaps2012} & A weighted sum of counters that no operator increases gives a resource budget. LM-cut on the task without these counters, with resource use as operator cost, bounds the remaining need. States that need more than the budget are pruned \\
G4 & Parameter-symmetry breaking & A & \citealp{walsh-ecai2006,sievers-et-al-icaps2019} & CSP-style ordering constraints on interchangeable schema parameters during grounding; removes operators that are identical after the swap \\
G5 & Projection of static-only parameters & A & \citealp{helmert-aij2009,correa-et-al-icaps2020} & \citet{correa-et-al-icaps2020} keep one witness for parameters that occur only in preconditions during lifted successor generation. Altair does so during grounding, for parameters that occur only in static conditions \\
L7 & Lifted object symmetry (rank-order binding) & A & \citealp{fox-long-ijcai1999,fox-long-aips2002,vanhentenryck-et-al-ijcai2003,sievers-et-al-icaps2019} & Interchangeable-value symmetry breaking moved inside the joins of lifted successor generation, with object groups recomputed per state, as by \citet{fox-long-aips2002} \\
H3 & Relaxed-operator decomposition per operator shape & A & \citealp{helmert-aij2009,areces-et-al-icaps2014,correa-et-al-icaps2021} & Rule splitting reconstructed from the ground operators after $h^2$ pruning, separately for each group of operators of a schema with the same precondition and add-effect predicates, with a tolerance for lossy joins (over-approximation) \\
H10 & Consumption counters & A & \citealp{haslum-geffner-ecp2001,nakhost-et-al-icaps2012} & Resource-feasibility test where the resources are single-use facts \\
S3 & Forced-move chains & A & \citealp{coles-coles-ecai2010,nissim-et-al-ecai2012,junghanns-schaeffer-aij2001} & Applied whenever a state has exactly one applicable operator, without tunnel analysis: the state inherits the heuristic value of its parent. Only used for large tasks without axioms \\
S8 & Bulk (partial) expansion of wide states & A & \citealp{yoshizumi-et-al-aaai2000,richter-helmert-icaps2009,vidal-icaps2004} & Partial expansion in multi-queue GBFS, only for states with very many successors: preferred successors first, the rest later in chunks \\
B5 & Incremental derived predicates (DRed) & A & \citealp{gupta-et-al-sigmod1993} & Datalog view maintenance applied to PDDL axioms per successor \\
D2 & Widened dead-end certificates & A & \citealp{steinmetz-hoffmann-aij2017,lipovetzky-et-al-icaps2016} & Dead-end sets generalized as by \citet{steinmetz-hoffmann-aij2017}, but for the plain delete relaxation, kept in a store of 64 sets, and also used to prune successors in the width-based search, which does not evaluate them. The lifted search keeps its own sets without generalization \\
D3 & Numeric-counter scales and FF overshoot penalty & A & \citealp{do-kambhampati-jair2003,helmert-aij2009} & Numeric scales inferred automatically from mutex groups of a propositional task, so that Sapa's resource adjustment of relaxed plans applies to classical planning \\
D4 & Linear counter invariants & A & \citealp{murata-ieee1989,gerevini-schubert-aaai1998,helmert-aij2009} & Exact linear invariants linking inferred numeric counters to weighted facts, used for preprocessing pruning \\
D6 & Deadlines on a one-way counter & A & \citealp{hoffmann-nebel-jair2001,gerevini-et-al-jair2006} & Stage-ordered FF extraction and deadline penalty derived from automatically detected one-way counters \\
D7 & Stranded-resource penalty & A & \citealp{coles-et-al-icaps2008b,hoffmann-nebel-jair2001} & Adds a penalty to the FF heuristic for each fact that can be produced only once, currently holds, and can no longer be consumed by any relaxed-reachable action (e.g., a filled air tank left behind) \\
D8 & Walk capacity of consumption counters & A & \citealp{nakhost-et-al-icaps2012,vandenbriel-et-al-cp2007} & Dead-end test: a state is pruned if the single-use facts that a walk can still reach do not suffice for the remaining counter steps, for one counter or for several jointly (bipartite matching) \\
D9 & Counter-step search & A & \citealp{junghanns-schaeffer-aij2001,lipovetzky-geffner-aaai2017,hoffmann-nebel-jair2001,coles-smith-jair2007} & Each search step changes exactly one numeric counter and finds the actions in between by bounded breadth-first search. The heuristic estimates chains of counters that must support each other, and a second queue uses novelty over counter values \\
D11 & Plan-space local search & A & \citealp{gerevini-et-al-jair2003,minton-et-al-aaai1990} & Min-conflicts repair of an executed operator sequence instead of LPG's action graphs: inapplicable steps are skipped, and operators that add a missing goal fact are inserted where they are applicable. Runs as an auxiliary episode beside GBFS \\
D12 & Locked action chains in successor generation & A & \citealp{junghanns-schaeffer-aij2001,botea-et-al-jair2005,areces-et-al-icaps2014} & Automatic lock-fact detection with on-the-fly chain completion during successor generation \\
D13 & Lifted composition of split actions & A & \citealp{areces-et-al-icaps2014,haslum-ijcai2007,botea-et-al-jair2005} & Automatically recognizes and reverses action-splitting encodings at the lifted level before grounding \\
D15 & Residual object symmetries after a one-way counter & A & \citealp{gent-et-al-cp2005,fox-long-aips2002,domshlak-et-al-icaps2012,shleyfman-et-al-aaai2015} & Conditional symmetry breaking transferred to planning: detects objects that become interchangeable once a one-way counter has reached its last value, because the operators that distinguish them can no longer be applied \\
\end{longtable}

\paragraph{Re-implementations (R, 29).} \texttt{P1} NNF, lifted DNF splitting, existential variables as parameters (\citealp{gazen-knoblock-ecp1997,helmert-aij2009}); \texttt{P2} Universal conditions as residual formulas (\citealp{gazen-knoblock-ecp1997,helmert-aij2009}); \texttt{P3} Negative literals as complement facts (\citealp{gazen-knoblock-ecp1997}); \texttt{G1} Semi-naive join-based relaxed reachability (\citealp{helmert-aij2009,bancilhon-ramakrishnan-sigmod1986}); \texttt{G2} Join order by estimated fan-out (\citealp{helmert-aij2009,selinger-et-al-sigmod1979}); \texttt{G3} Conditional effects as rules (\citealp{helmert-aij2009}); \texttt{G7} Counting-based firing of variable-free rules (\citealp{dowling-gallier-jlp1984}); \texttt{L2} Lifted successor generation as join queries (\citealp{correa-et-al-icaps2020}); \texttt{L3} Adaptive joins (\citealp{correa-et-al-icaps2020,haralick-elliott-aij1980}); \texttt{L5} Goal-count queues with novelty (\citealp{correa-seipp-icaps2022,lipovetzky-geffner-aaai2017}); \texttt{PP1} Derived-fact relevance pruning (\citealp{helmert-jair2006}); \texttt{PP2} $h^2$ forward pruning (\citealp{haslum-geffner-aips2000,alcazar-torralba-icaps2015}); \texttt{PP3} $h^2$ backward pruning (\citealp{alcazar-torralba-icaps2015}); \texttt{PP4} Mutex templates (\citealp{helmert-aij2009,fiser-aaai2020}); \texttt{PP5} Ground-level groups, $h^2$ cliques (\citealp{edelkamp-helmert-ecp1999,alcazar-torralba-icaps2015,fiser-komenda-jair2018}); \texttt{PP8} Negated derived facts in the relaxation (\citealp{helmert-jair2006}); \texttt{H1} FF with preferred operators (\citealp{hoffmann-nebel-jair2001,bonet-geffner-aij2001,richter-helmert-icaps2009,richter-westphal-jair2010}); \texttt{H6} Landmarks (\citealp{keyder-et-al-ecai2010,richter-et-al-aaai2008,richter-westphal-jair2010,hoffmann-et-al-jair2004}); \texttt{H7} Width-2 novelty (\citealp{lipovetzky-geffner-ecai2012,katz-et-al-icaps2017}); \texttt{S1} Multi-queue GBFS with preferred operators (\citealp{richter-helmert-icaps2009,richter-westphal-jair2010,katz-et-al-icaps2017}); \texttt{S4} Object-symmetry pruning (ground) (\citealp{fox-long-ijcai1999,fox-long-aips2002,pochter-et-al-aaai2011}); \texttt{S6} BFWS-style width search (\citealp{lipovetzky-geffner-aaai2017}); \texttt{B1} Unary-projection heuristic in the lifted search (\citealp{lauer-et-al-ijcai2021}); \texttt{B2} Second lifted search on a decomposed delete relaxation (\citealp{correa-et-al-icaps2021,correa-et-al-aaai2022,helmert-aij2009}); \texttt{B6} Plan shortening (\citealp{nakhost-muller-icaps2010}); \texttt{B9} Preferred-only expansion for $\geq$ 1M operators (\citealp{hoffmann-nebel-jair2001}); \texttt{D1} Goal completion from $h^2$ mutex groups (\citealp{alcazar-et-al-ijcai2013,alcazar-torralba-icaps2015}); \texttt{D10} Goal perimeter search (\citealp{dillenburg-nelson-aij1994,kaindl-kainz-jair1997}); \texttt{D14} Ground locked-chain composition (\citealp{haslum-ijcai2007,junghanns-schaeffer-aij2001}).

\paragraph{Engineering (E, 27).} \texttt{P4} Action costs ignored; \texttt{G6} Duplicate-operator removal; \texttt{G8} Composite index on static atoms; \texttt{G9} Grounding in resumable time slices, at most 10 million action instances; \texttt{L4} Cap on instances per action schema, rotating candidate lists (\citealp{yoshizumi-et-al-aaai2000}); \texttt{L6} Memory policy of the lifted search (\citealp{lipovetzky-geffner-ecai2012}); \texttt{PP6} Packed finite-domain states (\citealp{edelkamp-helmert-ecp1999}); \texttt{PP7} Axiom evaluation (\citealp{helmert-jair2006}); \texttt{H2} Watched-precondition propagation (\citealp{moskewicz-et-al-dac2001}); \texttt{H4} Relaxation simplifications; \texttt{H5} Dominated relaxed-action removal; \texttt{S2} Deferred evaluation with re-queueing (\citealp{richter-helmert-icaps2009}); \texttt{S7} Time sharing among episodes (\citealp{valenzano-et-al-icaps2010}); \texttt{S9} Lazy successors (probes, memory pressure) (\citealp{richter-helmert-icaps2009}); \texttt{S10} Memory budget policy; \texttt{S12} Successor generator: operator groups by a second precondition (\citealp{helmert-jair2006}); \texttt{S13} Axiom-heavy settings; \texttt{V1} Re-execution on the ground task; \texttt{V2} Independent validator, safe-mode retry (\citealp{howey-et-al-ictai2004}); \texttt{B3} Grounder on its own thread (strict hand-over); \texttt{B4} 300\,s default limit; \texttt{B7} Successor index by rarest precondition (\citealp{helmert-jair2006}); \texttt{B8} Pair novelty: dense row table, time cut-off (\citealp{lipovetzky-geffner-ecai2012}); \texttt{B11} Axiom-heavy queue and look-ahead rules; \texttt{B12} Lower overhead on tasks with very many conditional effects; \texttt{D16} Stalled main-search transfer to width search; \texttt{D17} Derived-predicate basic-fact storage and conflict repair (\citealp{helmert-aij2009}).

\end{document}